\documentclass[lettersize,journal]{IEEEtran}
\usepackage{amsmath,amsfonts}
\usepackage{amssymb,amsthm,mathtools}
\usepackage{algorithmic}
\usepackage{algorithm}
\usepackage{array}
\usepackage[caption=false,font=normalsize,labelfont=sf,textfont=sf]{subfig}
\usepackage{textcomp}
\usepackage{stfloats}
\usepackage{url}
\usepackage{verbatim}
\usepackage{graphicx}
\usepackage{cite}
\newtheorem{theorem}{Theorem}

\newtheorem{lemma}{Lemma}

\newtheorem{assumption}{Assumption}

\newcommand{\R}{\mathbb{R}}
\newcommand{\E}{\mathbb{E}}
\newcommand{\1}{\mathbf{1}}
\newcommand{\cN}{\mathcal{N}}
\newcommand{\cM}{\mathcal{M}}
\newcommand{\cS}{\mathcal{S}}
\newcommand{\cA}{\mathcal{A}}
\newcommand{\cF}{\mathcal{F}}
\newcommand{\Proj}{\operatorname{Proj}}
\newcommand{\diag}{\operatorname{diag}}
\newcommand{\KL}{D_{\mathrm{KL}}}

\newcommand{\ip}[2]{\left\langle #1,#2\right\rangle}

\newcommand{\Unif}{\operatorname{Unif}}
\allowdisplaybreaks

\allowdisplaybreaks
\usepackage{url}
\usepackage{hyperref}
\hypersetup{
	colorlinks=true,
	linkcolor=black,
	filecolor=blue,
	citecolor = blue,      
	urlcolor=blue,
}
\begin{document}

\title{Distributed Natural Policy Gradient Primal--Dual Methods for Constrained Multi-Agent Reinforcement Learning}

\author{Chenhua Fan, Xuanyu Cao, Honghao Wei\thanks{The authors are with the School of Electrical Engineering and
Computer Science, Washington State University, Pullman, WA, USA
(e-mail: chenhua.fan@wsu.edu, xuanyu.cao@wsu.edu, honghao.wei@wsu.edu,).}\thanks{Corresponding author: Chenhua Fan.}}

\maketitle

\begin{abstract}

Multi-agent systems arise in many real-world applications, including connected vehicles, robot teams, and wireless networks. Distributed reinforcement learning enables agents in these systems to learn coordinated policies using local observations and communication with their neighbors. In many applications, however, agents must also satisfy safety or resource constraints defined at the system level. Enforcing such constraints is challenging because no agent can evaluate the global cost from its local observations alone. Existing natural policy gradient primal--dual methods provide convergence guarantees for single-agent constrained Markov decision processes, whereas existing decentralized learning methods primarily address unconstrained objectives or agent-specific constraints. In this paper, we develop a distributed natural policy gradient primal--dual method for learning decentralized policies under a global cost constraint. Each agent updates its policy using the conditional advantages of the reward and constraint components affected by its actions and coordinates a Lagrange multiplier with its neighbors, without exchanging policy parameters or using gradient tracking. We further introduce an efficient event-triggered communication mechanism to reduce multiplier broadcasts. Under tabular softmax policies, self-local costs, and strict feasibility of a product policy, we establish $O(M^{-1/5})$ bounds for both the average squared primal Lagrangian stationarity residual and the constraint violation of the output mixture policy. Here, $M$ counts all rollouts under the specified conditional sampling oracle with a fixed batch size, excluding the cost of acquiring conditional initial states. Experiments on a cognitive-radio network illustrate the learning performance and communication savings of the proposed approach.

\end{abstract}


\section{Introduction}
\label{sec:intro}

\IEEEPARstart{N}{etworked} multi-agent systems arise in many applications, including wireless networks, smart grids, and robot teams. For example, cognitive-radio and cellular networks coordinate transmit power across many transceivers, smart grids dispatch distributed energy resources across buses, and fleets of robots or sensors operate in a shared workspace.  In these settings, a team of autonomous agents must act \emph{cooperatively} to optimize a shared objective, even though each agent observes only its local state and can communicate with a limited number of neighbors~\cite{zhang2021multi,zhang2018fully,bu2008comprehensive}. Reinforcement learning~(RL) provides a way to learn control policies through interaction with the environment without prior knowledge of the transition dynamics. Its extension to multi-agent systems has led to considerable progress in learning decentralized policies~\cite{zhang2021multi,qu2020scalable,lin2021multi}.  In many applications, however, optimizing the team objective alone is insufficient: the agents must also satisfy safety and resource constraints. For example, connected and autonomous vehicles must coordinate their decisions while controlling collision risks when merging or navigating intersections and roundabouts~\cite{zheng2024safe}. Robot teams must avoid collisions and maintain formation while navigating toward shared objectives~\cite{dawood2024safe}. In edge-intelligence systems, distributed devices jointly allocate communication and computing resources under latency and energy constraints~\cite{tilahun2023multiagent}. Similar coupled decisions arise in integrated terrestrial--satellite networks, where user association, caching, and transmission power jointly determine latency and energy efficiency~\cite{nauman2023dynamic}. These requirements can be modeled using constrained Markov decision processes~(CMDPs)~\cite{altman1999constrained}, but they are more difficult to enforce when the relevant cost information is distributed across agents.

In multi-agent CMDPs with \emph{global} constraints. Rather than imposing an independently enforceable constraint on each agent, the system limits an aggregate discounted cost formed from the local cost contributions of all agents. Such constraints arise in networked decision-making and distributed optimization~\cite{chang2014distributed,lu2021decentralized}, for example, when the system imposes a limit on total risk, energy consumption, congestion, or interference. No individual agent can therefore determine from its local observations alone whether the joint policy is globally feasible. Independent local primal--dual updates are generally insufficient: the agents must coordinate a common Lagrange multiplier based on their local cost estimates~\cite{ding2022convergence,chang2014distributed}.

A centralized coordinator could collect all local cost measurements, evaluate the aggregate constraint, and broadcast a common multiplier. However, this concentrates the communication and computation burden at a single node and makes the system dependent on that node, limiting scalability~\cite{chang2014distributed,chen2022communication}. We therefore seek a distributed solution in which agents coordinate the global constraint multiplier using local cost measurements and communication \emph{only} with their neighbors.

Reducing communication, however, may affect the convergence of the learning algorithm. In our setting, agents exchange local multipliers to coordinate their responses to the aggregate constraint gap. When transmissions are skipped, agents use previously received multipliers, which introduces errors into both the multiplier-consensus and policy-update recursions. An event-triggered protocol must therefore balance communication savings against the effects of stale information on learning and constraint satisfaction~\cite{nowzari2019event,xu2019class}.

\textbf{These considerations lead to three coupled technical questions.} First, how can agents recover the correct global constraint signal from distributed local cost estimates without a central coordinator? Second, can simultaneous local policy updates under a decentralized product policy be shown to approach primal Lagrangian stationarity while the output policy mixture approaches feasibility? Third, can redundant communication in the dual-coordination layer be suppressed without allowing the resulting stale-information error to dominate the learning dynamics?

The single-agent setting provides an important point of reference. The Natural Policy Gradient Primal--Dual (NPG-PD) method of Ding \textit{et al.}~\cite{ding2020natural,ding2022convergence} establishes $\mathcal O(T^{-1/2})$ optimality-gap and feasibility guarantees under its policy and estimation settings, building on the global-convergence theory of natural policy gradient~\cite{agarwal2021theory}. These guarantees and sampling settings differ from the squared stationarity residual and conditional-rollout count studied here.  In the multi-agent direction, a rich line of work studies unconstrained networked MARL, using consensus over value functions or policy parameters to learn team-average returns~\cite{zhang2018fully,qu2020scalable,lin2021multi,LiuWeiYin_22}. Constrained multi-agent RL has also begun to receive attention---e.g.\ decentralized policy-gradient descent-ascent for safe MARL~\cite{lu2021decentralized}. The closest decentralized constrained-MARL method is Safe Dec-PG~\cite{lu2021decentralized}, which considers agent-specific safety constraints that depend on the joint policy and uses synchronous consensus and gradient tracking over local copies of the policy parameters. Its formulation assumes globally observable states and joint actions, and its analysis guarantees convergence to a neighborhood of a first-order stationary point of a nonconvex--concave minimax problem. It therefore does not address the setting where decentralized policies depend only on local states, a single constraint aggregates cost contributions across the network, and the agents must coordinate a common dual signal without continuously exchanging policy parameters. Meanwhile, existing event-triggered MARL and distributed optimization methods reduce communication in policy-gradient, action-selection, or generic consensus procedures~\cite{nowzari2019event,hu2023event}. Our analysis instead controls how stale scalar multipliers affect both primal Lagrangian stationarity and mixture feasibility under an aggregate discounted-cost constraint.

With coupled rewards, simultaneous local updates operate over a generally nonconvex product-policy problem. The joint advantage need not equal the sum of the local conditional advantages used by the agents. Consequently, a performance-difference argument for a single-agent CMDP does not automatically establish global optimality for decentralized policies. We therefore study primal Lagrangian stationarity together with feasibility of an episode-level mixture of the learned product policies.

We consider $N$ agents on an undirected communication graph with factored dynamics and neighborhood-coupled rewards and costs; the team maximizes the average discounted reward subject to a single global cost constraint. We address these problems with a distributed NPG-PD architecture that combines local natural-policy-gradient updates with neighbor-based coordination of the global constraint multiplier. The algorithm uses the current sampled cost gap directly in its projected multiplier update; it does not require an auxiliary gradient tracker.

The main contributions of this work are summarized as follows.

\begin{enumerate}
    \item \textbf{Distributed NPG-PD for networked CMDPs with a global constraint.}
    We propose distributed NPG-PD, a sample-based NPG-PD method in which each agent runs a natural-policy-gradient step using a sampled conditional Lagrangian advantage, while local copies of the multiplier are coordinated through neighbor-to-neighbor mixing and projected updates with local sampled cost gaps. The analysis explicitly controls multiplier disagreement, stale broadcasts, and stochastic advantage estimates; it does not assume that the network-average multiplier equals the global constraint gap.
    
    \item \textbf{Convergence guarantees.}
    Under finite tabular softmax parameterization, self-local costs, a strictly feasible product policy, and the specified conditional geometric-rollout oracle, we prove an $\mathcal O(T^{-1/5})$ rate for both the time-averaged expected squared Fisher stationarity residual and the constraint violation of the output mixture. Strict feasibility controls the time-averaged multiplier, while a recentered cost-advantage identity controls Lagrangian curvature through the current primal residual. These estimates establish the rate with a fixed batch size. For fixed problem dimensions and discount factor, the total conditional-rollout count is $M=\Theta(T)$, yielding an $\mathcal O(M^{-1/5})$ bound for both quantities.

 \item \textbf{Event-triggered communication with convergence guarantees.}
    To reduce the communication burden of dual coordination, we add an event-triggered protocol in which each agent broadcasts its multiplier when its change from the last broadcast exceeds $\sigma_t=\eta_\lambda c_0(t+1)^{-\alpha}$. Applied before mixing, this rule preserves the same convergence rate for $\alpha\ge1/5$ under the parameter schedules in our theorem. The disagreement and variation bounds permit active multiplier projections. The cognitive-radio case study examines reward--cost trajectories and communication use across network sizes, topologies, and constraint levels.

\end{enumerate}

\section{Related Work}

\paragraph{Constrained MDPs and primal-dual policy optimization}
Constrained Markov decision processes provide a principled framework for sequential decision-making under safety or resource constraints~\cite{altman1999constrained}.
Early approaches relied on linear programming~\cite{defariaslp2003} or actor--critic algorithms for constrained MDPs~\cite{borkar2005actor}.
More recently, policy gradient methods have been extended to the constrained setting.
Ding \textit{et al.}~\cite{ding2020natural,ding2022convergence} proposed the NPG-PD method that combines natural policy gradient ascent on the primal (policy) variable with projected subgradient descent on the dual (Lagrange multiplier) variable.
Under softmax parameterization, they established dimension-free global convergence at rate $\mathcal{O}(1/\sqrt{T})$ for both the optimality gap and the constraint violation.
Other work studies duality and safe exploration in CMDPs~\cite{paternain2019constrained,liu2021learning}. In episodic CMDPs, Triple-Q achieves sublinear regret and zero cumulative constraint violation for sufficiently many episodes~\cite{WeiLiuYin_22}. Model-free guarantees also cover infinite-horizon average-reward CMDPs~\cite{WeiLiuYin_22-2} and online CMDPs with anytime adversarial constraints~\cite{ZhuYuLee_25}.
However, these works focus on the single-agent setting and do not address the challenges arising from decentralized execution and limited inter-agent communication.

\paragraph{Multi-agent reinforcement learning over networks}

A first line of work studies scalability in unconstrained networked MARL by exploiting locality in the interaction graph. Qu \textit{et al.} ~\cite{qu2020scalable}  consider a networked MDP with static and local dependencies and develop a scalable actor--critic method based on spatial decay of the local value functions. 
Lin \textit{et al.} ~\cite{lin2021multi}  extend this localization principle to stochastic and potentially nonlocal dependency structures, deriving finite-time actor--critic error bounds whose constants depend on the rate at which information propagates through the network. Scalable and sample-efficient distributed policy gradient algorithms have also been developed for networked systems~\cite{LiuWeiYin_22}. These works do not address how locally observed cost contributions should be aggregated, priced, and controlled to enforce a network-wide feasibility condition. 
Lu \textit{et al.}~\cite{lu2021decentralized} formulate Safe Dec-PG for decentralized policy optimization with private rewards and agent-specific safety constraints. It does not provide a global policy-optimality bound or an explicit convergence rate for the team-level reward gap and aggregate constraint violation.

\section{Problem Settings}
\label{sec:prelim}

We consider a multi-agent system described by an undirected communication graph $G=(\mathcal V,\mathcal E)$, where $\mathcal V$ and $\mathcal E$ denote the vertex and edge sets, respectively. The system consists of $N=|\mathcal V|$ agents connected by the edges in $\mathcal E$. Each agent $n\in[N]=\{1,2,\cdots,N\}$ is associated with an infinite-horizon, $\gamma$-discounted, constrained Markov decision process $(\cS_n,\cA_n,P_n,r_n,c_n,d_n,\gamma,\rho_n)$, where $\cS_n$ and $\cA_n$ denote its state and action spaces, and $P_n:\cS_n\times\cA_n\times\cS_n\rightarrow[0,1]$ denotes its transition kernel. We assume that the reward and cost functions take values in $[0,1]$ and that $\gamma\in(0,1)$ is the discount factor. The global state and action are
  $s=(s_1,\dots,s_N)\in \cS=\prod_{n=1}^N \cS_n,\quad
a=(a_1,\dots,a_N)\in \cA=\prod_{n=1}^N \cA_n$ 
where $\cS_n,\cA_n$ are the corresponding state and action spaces of agent $n$. Agent $n$ interacts over the graph with its neighborhood $\mathcal{N}(n)\subseteq[N]$ including $n$ itself.
We assume that the transition kernel factorizes,
\[
P(s' \mid s,a)=\prod_{n=1}^N P_n(s_n' \mid s_n,a_n), 
\]
i.e., $s'_n$ depends only on $(s_n,a_n)$.
The local reward and cost of agent $n$ depends only on its neighborhood, denoted as
\(
r_n\big(s_{\mathcal{N}(n)},a_{\mathcal{N}(n)}\big),
c_n\big(s_{\mathcal{N}(n)},a_{\mathcal{N}(n)}\big).
\)
We define the global reward of the multi-agent system as the average on all individuals,
$\diamond(s,a)=\frac1N\sum_{n=1}^N \diamond_n(s_{\mathcal{N}(n)},a_{\mathcal{N}(n)}),\diamond\in\{r,c\}.$
Agents are controlled by their corresponding local policies $\pi_n:\cS_n\rightarrow \cA_n$, where $\pi_n(a_n |s_n)$ is 
the probability of selecting action $a_n$ given current state $s_n$. The joint policy $\pi:\cS\rightarrow \cA$ is decentralized as
$
\pi(a\mid s)=\prod_{n=1}^N \pi_n(a_n\mid s_n).
$
In this paper, we inplement the softmax policy parameterized by
$\theta_n:\cS_n\times \cA_n\rightarrow \mathbb{R}$ as
\[
\pi_{\theta_n}(a_n|s_n)=\frac{\text{exp}(\theta_n(s_n,a_n))}{\sum_{a'}\text{exp}(\theta_n(s_n,a'))},
\]
and write $\theta=(\theta_1,\dots,\theta_N)$ for the joint policy parameter. Local states that cannot be reached under any policy from the corresponding marginal of the initial distribution can be omitted from the policy tables. Throughout the analysis, $\cS_n$ denotes the retained local state space. Let $(s^0,a^0,s^1,a^1,\cdots)$ denote a trajectory generated under $\pi_\theta$, where superscripts index time steps. The value, action-value, and advantage functions are defined as
\[
\begin{aligned}
    V^{\pi_\theta}_\diamond(s)
    &=\mathbb{E}_{\pi_\theta}\Big[\sum_{t=0}^{\infty}\gamma^t\diamond(s^t,a^t)|s^0=s\Big],
    \\
    Q^{\pi_\theta}_\diamond(s,a)
    &=\mathbb{E}_{\pi_\theta}\Big[\sum_{t=0}^{\infty}\gamma^t\diamond(s^t,a^t)|s^0=s,a^0=a\Big],\\
    A^{\pi_\theta}_\diamond(s,a)&=Q^{\pi_\theta}_\diamond(s,a)-V^{\pi_\theta}_\diamond(s).
\end{aligned}
\]
Similarly, the local value function of agent $n$ is
$ V_{\diamond,n}^{\pi_\theta}(s_{\mathcal{N}(n)})
=\mathbb{E}_{\pi_\theta}\Big[\sum_{t=0}^{\infty}\gamma^t\diamond(s^t_{\mathcal{N}(n)},a^t_{\mathcal{N}(n)})|s^0_{\mathcal{N}(n)}=s_{\mathcal{N}(n)}\Big],
$
by substituted subscripts and denote $
    Q_{\diamond,n}^{\pi_\theta}(s_{\mathcal{N}(n)},a_{\mathcal{N}(n)}),A_{\diamond,n}^{\pi_\theta}(s_{\mathcal{N}(n)},a_{\mathcal{N}(n)})$ similarly. 
The discounted return for the parameterized policy $\pi_\theta$ under initial distribution $\rho:\cS\rightarrow\mathbb{R}$ is
\[
J_\diamond(\pi_\theta)= \mathbb{E}_{\pi_\theta,s^0\sim\rho}\Big[\sum_{t=0}^{\infty}\gamma^t\, \diamond(s^t,a^t)\Big],\quad \diamond\in\{r,c\}.
\]
We write $J_{\diamond,n}(\pi_\theta)$ for the discounted return of the corresponding component $\diamond_n$. The system is subject to a global cost limit $d\in[0,(1-\gamma)^{-1}]$. The objective of the decentralized constrained MARL problem is to solve
\begin{equation}
\label{eq:cmdp}
\max_{\theta}\; J_r(\pi_\theta)
\quad \text{s.t.}\quad J_{c}(\pi_\theta)\le d.
\end{equation}
Let $\theta^*$ denote an optimal solution of the multi-agent CMDP~\eqref{eq:cmdp}, with corresponding policy $\pi^*=\pi_{\theta^*}$.

\bigskip

The following two conditions are used for the joint stationarity and feasibility results; the primal stationarity bound also applies to neighborhood-dependent costs without either condition.

\begin{assumption}[Slater's condition]
\label{ass:slater}
Given the initial distribution $\rho$, there exists a strictly feasible product policy $\tilde\pi$ and a constant $\xi>0$ such that $J_c(\tilde\pi)\le d-\xi$.
\end{assumption}
Assumption~\ref{ass:slater} is the standard strict feasibility condition for CMDPs. We denote the strictly feasible policy $\tilde\pi$ in this assumption by $\pi_f$ in the analysis. We use this slack to control the time-averaged multiplier in the primal--dual analysis.

\begin{assumption}
\label{ass:main-self-local}
Each component cost satisfies $c_k(s,a)=c_k(s_k,a_k)$.
\end{assumption}

Assumption \ref{ass:main-self-local} fits the interference-budget example: each transmitter's contribution to interference at the primary receiver depends on its own power, while its throughput depends on neighboring transmissions. Despite the locality in constraint information, the global cost constraint continues to couple all agents through the
average of their discounted component costs.

\section{Distributed NPG-PD Framework}

The constrained objective in \eqref{eq:cmdp} resembles a standard single-agent CMDP, but neither a direct application of centralized NPG--PD nor independent local primal--dual learning is valid in the present setting.

First, centralized NPG--PD assumes that one learner can evaluate the global reward and constraint values and maintain a single Lagrange multiplier for the CMDP \cite{ding2020natural,ding2022convergence}. Here, however, agent $i$ observes only its local state and the reward and cost components available in its interaction neighborhood. In particular, no individual agent can evaluate the global cost gap
\begin{align}
J_c(\pi)-d
=
\frac1N\sum_{k=1}^{N}J_{c,k}(\pi)-d
\label{eq:global-gap-decomposition}
\end{align}
from its own observation stream. A direct centralized implementation would therefore require the repeated collection of local cost information and the subsequent broadcast of a common dual variable. Such a many-to-one and one-to-many coordination pattern conflicts with the intended decentralized architecture and introduces the communication and coordination bottlenecks.

Second, the correct policy direction for agent $i$ is not determined by the reward and cost component indexed by $i$ alone. Because a local action $a_i$ can enter every component $k$ satisfying $i\in\mathcal N(k)$, a change in $\pi_i$ can simultaneously affect multiple neighborhood reward and cost terms. Existing networked MARL methods exploit locality through consensus, localized critics, or distributed policy-gradient updates, but they do not directly derive the local block natural gradient of a team-level Lagrangian with a single globally coupled constraint \cite{zhang2018fully,qu2020scalable,chen2022communication}. Our construction instead keeps each policy fully decentralized, communicates only a scalar dual variable, and derives the policy block used by agent $i$ directly from the global Lagrangian.

These observations lead to two design principles. First, every agent must ascend the global Lagrangian along its own policy block using all reward and cost components affected by that block. Second, the local multiplier copies must be coordinated to be collectively optimized associated with the global constraint. The remainder of this section derives the corresponding primal and dual recursions.

\subsection{Lagrangian Formulation and Local Policy Update}

We form the Lagrangian of the constrained problem~\eqref{eq:cmdp} by introducing a dual variable $\lambda \geq 0$ for the cost constraint:
\begin{align}
\mathcal L(\pi,\lambda)
=
J_r(\pi)-\lambda\bigl(J_c(\pi)-d\bigr),
\qquad \lambda\ge0.
\label{eq:sync-lagrangian}
\end{align}
Due to the neighboring, a change in one agent's policy can affect several reward and cost components and therefore its update must account for these effects on the team objective. 
To construct the policy direction, define the components affected by agent $i$ as
\begin{equation*}
\mathcal M(i)=\{k:i\in\mathcal N(k)\},
\qquad m_i=|\mathcal M(i)|.
\label{eq:sync-affected-set}
\end{equation*}
Factorized dynamics ensure that components outside $\cM(i)$ contribute no derivative with respect to $\theta_i$, i.e.,
\[
\nabla_{\theta_i}J_{\diamond,k}(\pi_\theta)=0,
\quad
k\notin\cM(i).
\label{eq:sync-locality-zero-gradient}
\]

The dependence of $J_\diamond$ on $\theta_i$ is confined to the components in $\mathcal M(i)$. Summing their advantages accounts for agent $i$'s contribution to the team objective, including its effects on neighboring agents.

Let
\[
d_\rho^\pi(s)
=(1-\gamma)\sum_{h=0}^{\infty}\gamma^h
\Pr_{\rho,\pi}(s^h=s)
\]
and denote its local marginals by $d_{\rho,i}^\pi$.
The conditional affected-neighborhood advantage is
\begin{equation}
\mathcal A_{\diamond,i}^\pi(s_i,a_i)
=\frac1N\mathbb E_{d_\rho^\pi,\pi}
\left[
\sum_{k\in\mathcal M(i)}A_{\diamond,k}^\pi(s,a)
\,\middle|\,s_i,a_i
\right].
\label{eq:sync-conditional-advantage}
\end{equation}
Conditioning on $(s_i,a_i)$ averages over the other agents' states and actions to obtain a direction indexed by the local policy table. The factor $1/N$ follows from the team-average objective. This conditional averaging preserves the local policy-gradient identity below.

Writing $\psi_i=\nabla_{\theta_i}\log\pi_{\theta_i}(a_i\mid s_i)$, the policy-gradient decomposition gives
\begin{equation}
\nabla_{\theta_i}J_\diamond(\pi_\theta)
=B\E_{d_{\rho,i}^{\pi_\theta},\pi_{\theta_i}}
          [\psi_i\mathcal A_{\diamond,i}^{\pi_\theta}].
\label{eq:sync-block-pg}
\end{equation}
where $B = (1-\gamma)^{-1}$.
Consequently, with $\mathcal A_{L,i}^{\pi,\lambda}
=\mathcal A_{r,i}^\pi-\lambda\mathcal A_{c,i}^\pi$, the natural-gradient equation has the statewise solution family
\begin{equation}
F_i(\theta)w_i=\nabla_{\theta_i}\mathcal L(\theta,\lambda),\qquad
w_i=B\mathcal A_{L,i}^{\pi_\theta,\lambda}+b_i(s_i)\1.
\label{eq:main-natural-gradient}
\end{equation}
Here $F_i=\E[\psi_i\psi_i^\top]$ is the Fisher Information Matrix, which is block diagonal because distinct agent's action scores have zero conditional mean. 
Thus the natural-gradient step can be computed directly from the local advantage table. We show the proofs for these identities in Appendix~\ref{app:local-gradients}.

\subsection{Conditional Rollout Estimation}
\label{sec:main-sampling}

To compute the local advantage function for each agent, we utilize following local Q-functions sampled through online rollouts. For a local pair $(s_i,a_i)$, define the conditional action value
\begin{equation}
\mathcal Q_{\diamond,i}^\pi(s_i,a_i)
=\frac1N\E_{d_\rho^\pi,\pi}
 \left[\sum_{k\in\cM(i)}Q_{\diamond,k}^\pi(s,a)
       \,\middle|\,s_i,a_i\right].
\label{eq:main-conditional-q}
\end{equation}
The goal is to estimate $\mathcal Q_{\diamond,i}^\pi(s_i,a_i)$, denoted as $\widehat Q_{\diamond,i}^{(t)}(s_i,a_i)$, where $t$ is the current iteration. The sampler draws the remaining state--action coordinates from this conditional occupancy law, then generates a continuation under $\pi^{(t)}$. The continuation has an independent geometric length $H\in\{1,2,\ldots\}$ satisfying $\Pr(H>h)=\gamma^h$. An undiscounted sum over this random horizon is an unbiased estimate of the infinite-horizon discounted return. 

After we estimated local Q-value for each state-action pair $\widehat Q_{\diamond,i}^{(t)}(s_i,a_i)$, the sampled value functions and advantages are calculated as
\begin{equation}
\begin{aligned}
\widehat V_{\diamond,i}^{(t)}(s_i)
&=\sum_{a_i}\pi_i^{(t)}(a_i\mid s_i)
                   \widehat Q_{\diamond,i}^{(t)}(s_i,a_i),\\
\widehat A_{\diamond,i}^{(t)}
&=\widehat Q_{\diamond,i}^{(t)}-\widehat V_{\diamond,i}^{(t)}.
\end{aligned}
\label{eq:main-sampled-baseline}
\end{equation}
Conditional on the pre-sampling history $\cF_t$, these advantages are unbiased for \eqref{eq:sync-conditional-advantage} by the following lemma.

\begin{lemma}
\label{lem:sampling-moments}
The estimators satisfy
\begin{equation}
\begin{aligned}
\E[\widehat A_{L,i}^{(t)}\mid\cF_t]
&=\cA_{r,i}^{\pi^{(t)}}
-\widetilde\lambda_i^{(t)}\cA_{c,i}^{\pi^{(t)}},\\
\E[\widehat J_{c,i}^{(t)}\mid\cF_t]
&=J_{c,i}(\pi^{(t)}).
\end{aligned}
\label{eq:A-unbiased}
\end{equation}
\end{lemma}

\subsection{Policy and Multiplier Updates}

Neighbor mixing coordinates the local penalties assigned to the shared constraint. Let $\lambda_i^{(t)}\in[0,\Lambda]$ be agent $i$'s multiplier and $\lambda_i^{b(t)}$ its most recent broadcast after the communication decision in iteration $t$. In synchronous setting, $b(t)=(t)$. Agent $i$ forms its Lagrangian multiplier
\begin{equation}
\widetilde\lambda_i^{(t)}=\sum_jw_{ij}\lambda_j^{b(t)}.
\label{eq:lambda_tilde}
\end{equation}
where $W\in\mathbb{R}^{N\times N}$ is a mixing matrix with elements $w_{ij}$ satisfying the following Assumption.

\begin{assumption}
    Let $W\in\mathbb{R}^{N\times N}$ be nonnegative and doubly stochastic, i.e., $\mathbf 1^\top W=\mathbf 1^\top$ and $W\mathbf 1=\mathbf 1$.
Let $J:=\tfrac{1}{N}\mathbf 1\mathbf 1^\top$ and assume the mixing contraction
\(
\beta :=\|W-J\|_2 < 1 .
\) \label{ass:doubly_stochastic}
\end{assumption}

The local sampled Lagrangian advantage and logit update are
\begin{equation}
\begin{aligned}
\widehat A_{L,i}^{(t)}
&=\widehat A_{r,i}^{(t)}
    -\widetilde\lambda_i^{(t)}\widehat A_{c,i}^{(t)},
    \qquad
\theta_i^{(t+1)}
=\theta_i^{(t)}+\eta_\pi B\widehat A_{L,i}^{(t)}.
\end{aligned}
\label{eq:theta_update}
\end{equation}
which is equivalent to
\begin{equation}
\pi_i^{(t+1)}(a_i\mid s_i)
\propto\pi_i^{(t)}(a_i\mid s_i)
       \exp\bigl(\eta_\pi B\widehat A_{L,i}^{(t)}(s_i,a_i)\bigr).
\label{eq:main-policy-step}
\end{equation}
For each local state, this update $\pi_i^{(t+1)}(\cdot\mid s_i)$ can be interpreted as
\begin{equation}
\begin{aligned}
\arg\max_{p\in\Delta(\cA_i)}\Bigl\{
\bigl\langle p,\widehat A_{L,i}^{(t)}(s_i,\cdot)\bigr\rangle
&-\frac{\KL\bigl(p\|\pi_i^{(t)}(\cdot\mid s_i)\bigr)}{\eta_\pi B}
\Bigr\}.
\end{aligned}
\label{eq:main-policy-prox}
\end{equation}
where $D_{\text{KL}}$ denotes the Kullback--Leibler divergence. The first term favors actions with larger sampled Lagrangian advantages, while the KL term limits changes from the current action distribution. The learning rate $\eta_\pi$ controls the balance between the two terms.

For the dual update, agent $i$ uses a separate batch of geometric-horizon rollouts initialized from $\rho$ to estimate its component discounted cost $\widehat J_{c,i}^{(t)}$ under the current policy $\pi^{(t)}$. It then performs the projected update
\begin{equation}
\begin{aligned}
\widehat g_i^{(t)}&=\widehat J_{c,i}^{(t)}-d,\\
\lambda_i^{(t+1)}
&=\Proj_{[0,\Lambda]}
 \bigl(\widetilde\lambda_i^{(t)}+\eta_\lambda\widehat g_i^{(t)}\bigr).
\end{aligned}
\label{eq:lambda_update}
\end{equation}
The projection radius $\Lambda$ is selected as a function of the prescribed training horizon $T$. Section~\ref{sec:theory} specifies its growth with $T$ and chooses a smaller dual learning rate to control changes in the Lagrangian during policy learning.

A positive sampled cost gap increases the multiplier before projection, while mixing propagates the effect of the local updates through the network. By Lemma~\ref{lem:sampling-moments}, the average sampled cost gap is conditionally unbiased for the global constraint gap:
\begin{equation}
\E\left[\frac1N\sum_i\widehat g_i^{(t)}\,\middle|\,\cF_t\right]
=J_c(\pi^{(t)})-d.
\label{eq:mean-sampled-cost-gap}
\end{equation}

\begin{algorithm}[t]
\caption{Distributed NPG-PD with Multiplier Broadcasts}
\label{alg:stationarity}
\begin{algorithmic}[1]
\REQUIRE $T,K,\eta_\pi,\eta_\lambda,W,\Lambda$, thresholds $\{\sigma_t\}$, and the sampler in Section~\ref{sec:main-sampling}.
\STATE Initialize all policies uniformly and set $\lambda_i^{(0)}=\lambda_i^{b(-1)}=0$ for every agent.
\FOR{$t=0,\ldots,T-1$}
\STATE All agents perform the following steps in parallel.
\IF{synchronous mode or $|\lambda_i^{(t)}-\lambda_i^{b(t-1)}|>\sigma_t$}
\STATE Broadcast $\lambda_i^{(t)}$; set $\lambda_i^{b(t)}=\lambda_i^{(t)}$.
\ELSE
\STATE Set $\lambda_i^{b(t)}=\lambda_i^{b(t-1)}$.
\ENDIF
\STATE Form $\widetilde\lambda_i^{(t)}$ by \eqref{eq:lambda_tilde}.
\STATE For each retained $(s_i,a_i)$, average $K$ conditional rollouts to obtain $\widehat Q_{r,i}^{(t)}$ and $\widehat Q_{c,i}^{(t)}$; form the baselines in \eqref{eq:main-sampled-baseline}.
\STATE Update the local policy by \eqref{eq:theta_update}.
\STATE Using independent rollouts of $\pi^{(t)}$ from $\rho$, estimate $\widehat J_{c,i}^{(t)}$ and update $\lambda_i^{(t+1)}$ by \eqref{eq:lambda_update}.
\ENDFOR
\STATE Select a common $\tau\sim\Unif\{0,\ldots,T-1\}$ and output $\pi^{(\tau)}$. For the stationarity statement, pair it with $\bar\lambda_\tau=N^{-1}\sum_i\lambda_i^{(\tau)}$.
\end{algorithmic}
\end{algorithm}

\section{Convergence Analysis}
\label{sec:theory}

We analyze the algorithm in three steps. We first bound the average squared primal Lagrangian stationarity residual and then study the constraint violation of the output policy mixture by comparing the iterates with a strictly feasible product policy. Finally, we combine the two bounds to establish a convergence rate with a fixed batch size.
\subsection{Primal Lagrangian Stationarity}

Define
\begin{equation}
\mathfrak S(\theta,\lambda)
=\sum_i\E_{d_{\rho,i}^{\pi_\theta},\pi_{\theta_i}}
                [ (\mathcal A_{L,i}^{\pi_\theta,\lambda})^2 ].
\label{eq:main-stationarity-measure}
\end{equation}

The following lemma relates $\mathfrak S(\theta,\lambda)$ to the gradient of the Lagrangian in the Fisher metric.
\begin{lemma}
\label{lem:fisher-stationarity}
For every policy $\pi_\theta$,
\begin{equation}
\nabla_\theta\mathcal L(\theta,\lambda)^\top F(\theta)^\dagger
\nabla_\theta\mathcal L(\theta,\lambda)
=B^2\mathfrak S(\theta,\lambda).
\label{eq:fisher-stationarity}
\end{equation}
In particular, $\mathfrak S(\theta,\lambda)=0$ if and only if
$\nabla_\theta\mathcal L(\theta,\lambda)=0$.
\end{lemma}
Let $\bar\lambda_t=N^{-1}\sum_i\lambda_i^{(t)}$ denote the network-average multiplier at iteration $t$. In the actual policy update, agent $i$ uses $\widetilde\lambda_i^{(t)}$ instead of $\bar\lambda_t$. The resulting difference in the expected Lagrangian advantage is
$-(\widetilde\lambda_i^{(t)}-\bar\lambda_t)\cA_{c,i}^{\pi^{(t)}}$. Even if the multipliers agree within an iteration, their common value can change between iterations. The policy step at iteration $t$ ends at $\mathcal L(\pi^{(t+1)},\bar\lambda_t)$, whereas the next policy step starts at $\mathcal L(\pi^{(t+1)},\bar\lambda_{t+1})$. Since the policy is unchanged between these two evaluations, the difference is
\[
\begin{aligned}
 &\mathcal L(\pi^{(t+1)},\bar\lambda_{t+1})
   -\mathcal L(\pi^{(t+1)},\bar\lambda_t)\\
 &\qquad=-(\bar\lambda_{t+1}-\bar\lambda_t)
             \bigl(J_c(\pi^{(t+1)})-d\bigr).
\end{aligned}
\]
Since $|J_c(\pi^{(t+1)})-d|\le B$, summing the one-step policy gains
incurs a correction of at most
$B\sum_{t<T}|\bar\lambda_{t+1}-\bar\lambda_t|$.
We thus track the mean squared deviation from $\bar\lambda_t$ within
a round and the total variation of $\bar\lambda_t$ across rounds.

Define
\begin{equation}
\begin{aligned}
\mathsf S_T&=\frac1T\sum_{t=0}^{T-1}
                  \E[\mathfrak S(\theta^{(t)},\bar\lambda_t)],\\
\mathcal D_T^2&=\frac1T\sum_{t=0}^{T-1}
       \E\|\widetilde\lambda^{(t)}-\bar\lambda_t\1\|_2^2,\\
\mathcal V_T&=\sum_{t=0}^{T-1}\E|\bar\lambda_{t+1}-\bar\lambda_t|.
\end{aligned}
\label{eq:main-error-quantities}
\end{equation}
Here $\mathsf S_T$ measures average primal stationarity, $\mathcal D_T^2$ measures the disagreement between the multipliers used by the agents and the current network average, and $\mathcal V_T$ measures the variation in the average multiplier across iterations.

The remaining challenge is to bound the gain from the stochastic primal update. With $\bar\lambda_t$ held fixed, the first-order term in the change of the Lagrangian is $\nabla_\theta\mathcal L(\theta^{(t)},\bar\lambda_t)^\top(\theta^{(t+1)}-\theta^{(t)})$. The actual gain also depends on the curvature of the Lagrangian along the update direction. We control this curvature using the local advantage estimates and their moments, together with $L_t=1+\max_i\widetilde\lambda_i^{(t)}$, which measures the size of the multipliers used in the primal update. Appendix~\ref{app:smoothness} provides the required curvature bounds.

The following theorem gives the upper-bound form of primal stationarity. 
\begin{theorem}
\label{lem:fb-generic}
Suppose
\begin{equation}
 (4\max_i |\mathcal S_i|-2)B\eta_\pi(1+\Lambda)\le\frac{1-\gamma}{2}.
 \label{eq:fb-small-step}
\end{equation}
Under Assumption \ref{ass:slater}, \ref{ass:main-self-local} and \ref{ass:doubly_stochastic}, for some constant $C_0$,
\begin{equation}
\begin{aligned}
 \mathsf S_T\le{}&\frac{4(1+2\Lambda)}{\eta_\pi BT}
       +2B^2\mathcal D_T^2+\frac{4\mathcal V_T}{\eta_\pi BT}\\
 &+\frac{4C_0\eta_\pi}{B^2T}\sum_{t=0}^{T-1}\E L_t^2
 +\frac{4C_0^2\eta_\pi^2}{B^4T}\sum_{t=0}^{T-1}\E L_t^4.
\end{aligned}
\label{eq:fb-generic}
\end{equation}
For $j=2,4$, the multiplier moments satisfy
\begin{equation}
 \frac1T\sum_{t=0}^{T-1}\E L_t^j
 \le(1+\Lambda)^{j-1}(1+N\mathcal M_T).
 \label{eq:fb-multiplier-moments}
\end{equation}
where
$L_t=1+\max_i\widetilde\lambda_i^{(t)}$.
\end{theorem}

Its proof combines Lagrangian smoothness with unbiased advantage estimates and a one-step ascent inequality. Telescoping the Lagrangian values produces the initial-range term, while changing the multiplier between rounds produces $\mathcal V_T$.
The last two terms account for the size of the sampled primal update.

\subsection{Constraint Violation}

For the following analysis, we define
the constraint violation as
\begin{equation}
 \mu_T\sim\frac1T\sum_{t<T}\pi^{(t)},\qquad
 \mathsf C_T=[J_c(\mu_T)-d]_+.
 \label{eq:main-output}
\end{equation}
where $[\cdot]_+=\max\{\cdot,0\}$. By the performance-difference identity,
for $\diamond\in\{r,c\}$,
\begin{equation}
\begin{aligned}
 &J_\diamond(\pi)-J_\diamond(\pi^{(t)})\\
 &\quad=B\sum_i\E_{d_{\rho,i}^{\pi},\pi_{i}}
                 [\cA_{\diamond,i}^{\pi^{(t)}}]
       +B\mathfrak T_\diamond(\pi;\pi^{(t)}).
\end{aligned}
\label{eq:main-transfer}
\end{equation}
where $\mathfrak T_\diamond(\pi;\pi^{(t)})
={}\E_{d_\rho^\pi,\pi}[A_\diamond^{\pi^{(t)}}]
-\sum_i\E_{d_{\rho,i}^\pi,\pi_i}
                    [\mathcal A_{\diamond,i}^{\pi^{(t)}}]$ captures difference between the
expected team advantage and the sum of the expected local advantages. For self-local costs, $A_c^{\pi^{(t)}}=\sum_i\cA_{c,i}^{\pi^{(t)}}$
at every state--action pair, so $\mathfrak T_c=0$. Meanwhile, rewards can
depend on neighboring agents and we
prove that $|\mathfrak T_r|\le C_r=B(1+N^{-1}\sum_i m_i)$.

One main challenge for the constraint violation analysis is that exact policy-gradient blocks \textbf{do not} imply exact performance comparisons across product policies. Plus, we cannot derive constraint guarantees from optimality gap via dual theory. We address this difficulty by comparing the iterates directly with the
strictly feasible policy $\pi_f$ from Assumption~\ref{ass:slater}.
We compare the policy updates with $\pi_f$ at the mean multiplier $m_t=\frac1N\1^\top\widetilde\lambda^{(t)}$,
and the dual updates with the fixed multiplier $\Lambda$ at the current
policy $\pi^{(t)}$. Adding these comparisons cancels their common term
$\mathcal L(\pi^{(t)},m_t)$. After averaging over rounds, the budget
slack of $\pi_f$ contributes at least $\frac\xi T\sum_{t=0}^{T-1}\E m_t\ge0$, while the
output policy contributes $\Lambda(J_c(\mu_T)-d)$. Since
$\mathfrak T_c=0$, the transfer error stays bounded by $BC_r$ as
$\Lambda$ grows. Dividing by $\Lambda$ and taking the positive part
therefore bounds $\mathsf C_T$, with a reward-transfer contribution of
at most $BC_r/\Lambda$. Choosing zero as the dual comparator in the
same argument gives the bound on $\mathcal M_T$ in the following lemma.

\begin{lemma}
\label{lem:fb-slater}
Use $m_t$, $\widetilde\Delta_t$, and
$\overline{\widetilde\Delta}_T$ from Appendix~\ref{app:network}, and define
$
 \mathcal M_T:=\frac1T\sum_{t=0}^{T-1}\E m_t.
$ Then
\begin{equation}
 \xi\mathcal M_T\le B+\Gamma_T.
 \label{eq:fb-first-moment}
\end{equation}
Moreover,
\begin{equation}
 \mathsf C_T\le
 \frac{B+\Gamma_T}{\Lambda}
       +\frac{\Lambda}{2\eta_\lambda T}.
 \label{eq:fb-direct-feasibility}
\end{equation}
where
 $\Gamma_T$ is a iterate-dependent constant.
\end{lemma}

\subsection{Convergence}
Combining the stationarity and feasibility bounds yields the main convergence result below. In particular, the result uses a fixed number of rollouts per table entry and per component cost estimate.
\begin{theorem}
\label{thm:main-improved}
Under Assumptions~\ref{ass:slater},
\ref{ass:main-self-local}, and \ref{ass:doubly_stochastic}, run Algorithm~\ref{alg:stationarity}
with any fixed integer $K\ge1$ and set $\sigma_t=0$. Choose
\begin{equation}
\begin{aligned}
 \Lambda&=\Lambda_0T^{1/5},&\eta_\pi&=c_\pi T^{-2/5},\\
 \eta_\lambda&=c_\lambda T^{-3/5},&\alpha&\ge1/5,
\end{aligned}
\label{eq:main-schedule}
\end{equation}
where $\Lambda_0\ge\max\{1,2B/\xi\}$, $c_\lambda>0$, and $c_0\ge0$.
Define $\mathfrak S_t:=\mathfrak S(\theta^{(t)},\bar\lambda_t)$. Let $s_{\max}=\max_i|\cS_i|$, $a_s=4s_{\max}-2$, and
$\tau_0=(1-\gamma)/2$. Take a fixed $c_\pi>0$ satisfying
\[
 a_sBc_\pi(1+\Lambda_0)\le\tau_0.
\]
Then, for constants independent of $T$,
\[
 \mathsf S_T=O(T^{-1/5}),\qquad \mathsf C_T=O(T^{-1/5}).
\]
Let $Q_{\rm tab}=\sum_i|\cS_i||\cA_i|$. The total number of rollouts under the specified oracle is $M=TK(Q_{\rm tab}+N)$, and the expected number of simulated transitions is $BM$. For fixed problem dimensions, discount factor, and batch size, both $\mathsf S_T$ and $\mathsf C_T$ are bounded by $O(M^{-1/5})$.

\end{theorem}
\begin{proof}
Appendix~\ref{app:fixed-batch} proves the multiplier first-moment bound,
recentered curvature bound, and stochastic one-step estimate, then
combines them with the network and feasibility comparisons to prove
the stated schedule and sample count.
\end{proof}

The key to obtaining the fixed-batch rate is to control the curvature of the Lagrangian without relying only on the projection radius. A direct smoothness bound introduces a term $\eta_\pi\Lambda^3$ in the stationarity estimate. We instead use the comparison with the Slater policy to bound the average mixed multiplier by a constant. We then freeze the current cost advantage and bound the Lagrangian curvature in terms of the current primal residual. Using exponential moments of the geometric rollout horizon to control the random update yields the sharper estimate
\begin{equation}
\begin{split}
 \mathsf S_T=O\!\left(
 \frac{\Lambda}{\eta_\pi T}+\eta_\pi\Lambda
 +\eta_\pi^2\Lambda^3+\eta_\lambda^2
 +\frac{\eta_\lambda}{\eta_\pi}\right).
\end{split}
\label{eq:main-new-bound}
\end{equation}
Under the schedule in \eqref{eq:main-schedule}, these five terms decay with exponents $2/5,1/5,1/5,6/5,1/5$, respectively. The comparison with the Slater policy and the dual comparator $\Lambda$ yields the same $1/5$ exponent for $\mathsf C_T$. Thus, both guarantees hold without a global optimality assumption.

\section{Event-Triggered Mechanism}
\label{sec:et}

To reduce the number of multiplier broadcasts, each agent reuses its last broadcast value as long as the difference from its current multiplier remains within a prescribed tolerance. The test is performed before mixing, so the same error bound applies to the mixed multiplier used in both the policy and dual updates. At iteration $t$, agent $i$ broadcasts if
\begin{equation}
|\lambda_i^{(t)}-\lambda_i^{b(t-1)}|>\sigma_t.
\label{eq:main-trigger}
\end{equation}
Otherwise, its neighbors retain the previous copy. With
$e^{(t)}=\lambda^{b(t)}-\lambda^{(t)}$, we have the following guarantees
\begin{equation}
\|e^{(t)}\|_\infty\le\sigma_t,\qquad
\|e^{(t)}\|_2\le\sqrt N\sigma_t.
\label{eq:main-stale-error}
\end{equation}

Both the policy and the dual update now use
\begin{equation}
 \widetilde\lambda^{(t)}
 =W\lambda^{b(t)}=W\lambda^{(t)}+We^{(t)} .
 \label{eq:main-triggered-update}
\end{equation}
Thus a skipped message from $j$ changes agent $i$'s mixed multiplier by
$w_{ij}e_j^{(t)}$ relative to a fresh message at the same iterate.
Summing over neighbors gives a multiplier error $(We^{(t)})_i$ of magnitude
at most $\sigma_t$. This error directly changes the cost advantage
weight in the next policy step. It also changes the starting point of
the projected dual step. For any $\ell\in[0,\Lambda]$, expanding the
squared distance to $\ell\1$ and using \eqref{eq:main-stale-error} gives
\[
 \|\widetilde\lambda^{(t)}-\ell\1\|_2^2
 \le \|\lambda^{(t)}-\ell\1\|_2^2
       +2N\Lambda\sigma_t+N\sigma_t^2 .
\]
The additional terms add up over rounds. After the normalization in
the dual comparison, their total contribution is bounded by
\begin{equation}
 E_T=\frac{\Lambda}{\eta_\lambda T}\sum_{t<T}\sigma_t
       +\frac{1}{2\eta_\lambda T}\sum_{t<T}\sigma_t^2 .
 \label{eq:main-trigger-comparison}
\end{equation}

We choose the step-size-scaled threshold
\begin{equation}
\sigma_t=\eta_\lambda c_0(t+1)^{-\alpha},\qquad
c_0\ge0,\quad\alpha>0.
\label{eq:main-threshold}
\end{equation}
The decay in $t$ progressively tightens the tolerance as training proceeds. Setting $c_0=0$ exactly retrieves the synchronous iterates. The factor $\eta_\lambda$ keeps the stale-communication perturbation on the scale of a dual innovation, as quantified by \eqref{eq:main-network-recursion}. 

\begin{theorem}
\label{thm:et-fifth}
Use the model, initialization, batch size, and horizon-dependent
parameters of Theorem~\ref{thm:main-improved}, and \begin{equation}
 \sigma_t=c_0\eta_\lambda(t+1)^{-\alpha},\qquad \alpha\ge1/5 ,
 \label{eq:theorem-threshold}
\end{equation}
then
\begin{equation}
 \max\{\mathsf S_T,\mathsf C_T\}
 \le C\left(T^{-1/5}+\frac{E_T}{\Lambda}\right).
 \label{eq:main-triggered-rate}
\end{equation}
Consequently, $\mathsf S_T=O(T^{-1/5})$ and $\mathsf C_T=O(T^{-1/5})$.
\end{theorem}

To characterize the effect of event-triggered communication on the multiplier updates, define
\[
\Delta_t=\left(\E\|(I-J)\lambda^{(t)}\|_2^2\right)^{1/2},
\qquad u_K=1+\frac{1+\gamma}{K}.
\]
Here, $\Delta_t$ measures the disagreement among the local multipliers. The projection and mixing estimates in Appendix~\ref{app:network} imply
\begin{equation}
\Delta_{t+1}\le\beta\Delta_t+\beta\sqrt N\sigma_t
                      +\eta_\lambda\sqrt N B\sqrt{u_K}.
\label{eq:main-network-recursion}
\end{equation}
 Thus disagreement is driven by local stochastic innovations and stale communication, both filtered through the mixing contraction. By \eqref{eq:main-threshold} and summation from $t=0$ with zero initialization,
\begin{equation}
\Delta_t\le
\frac{\eta_\lambda\sqrt N(B\sqrt{u_K}+\beta c_0)}{1-\beta}.
\label{eq:main-network-bound}
\end{equation}
This bound depends on the network size and connectivity through $N$ and $\beta$. In particular, the additional error due to skipped broadcasts is of the same order in $\eta_\lambda$ as the error in the synchronous method, so the event-triggered mechanism preserves the order of the disagreement bound.

\section{Experiments}
\label{sec:experiments}

We evaluate distributed NPG-PD with event-triggered communication on a wireless resource management problem based on a cognitive-radio network with energy harvesting. Unless otherwise specified, experiments are repeated over $3$ random seeds. We report the mean and use shaded regions to indicate $\pm 1$ standard deviation. Motivated by the theoretical assumption that rewards and costs lie in $[0,1]$, we normalize each raw reward and cost by its empirical maximum ($R_{\max}$ and $C_{\max}$, respectively), estimated from random rollouts before training. This normalization also helps balance the scales of the primal and dual updates.

\subsection{Environment Description}
 
We consider a network of $N$ secondary user transmitter-receiver pairs deployed in a two-dimensional area $[-1, 1]^2$ according to a random geometric graph model. Agent $n$ is located at position $\ell_n$, and two agents are connected by an edge in $\mathcal{E}$ if their Euclidean distance is at most a connectivity radius $R > 0$. A primary user is located at a fixed position $\ell_u$.

\paragraph{State and action}
Each agent $n$ maintains a discrete energy buffer $e_n \in \{0, 1, \ldots, E_{\max}\}$ representing its available battery level. The local state is $s_n = e_n$, and the action $a_n \in \{0, 1, \ldots, P_{\max}\}$ is the discrete transmit power level chosen by agent~$n$, subject to the constraint $a_n \leq e_n$ (i.e., an agent cannot transmit more power than its current battery level).

\paragraph{Transition dynamics}
After transmitting at power level $a_n$, agent $n$'s energy is updated as
\[
e_n^{t+1} = \mathrm{clip}\big(e_n^t - \kappa\, a_n^t + h_n^t,\; 0,\; E_{\max}\big),
\]
where $\kappa$ is the energy consumption rate and $h_n^t$ is the stochastic energy harvest: $h_n^t = h_{\mathrm{size}}$ with probability $p_h$ and $h_n^t = 0$ otherwise. The transition factorizes across agents since each agent's next state depends only on its own state and action.

\paragraph{Reward function}
Agent $n$'s reward captures the signal-to-interference-plus-noise ratio (SINR) at its receiver, minus a linear power cost:
\begin{equation}
\label{eq:reward}
r_n = u\, \log\!\bigg(1 + \frac{D\, a_n}{\sum_{k \in \mathcal{N}(n),\, k \neq n} a_k\, g_{kn} + \sigma^2_{\mathrm{noise}}}\bigg) - l\, a_n,
\end{equation}
where $g_{kn} = \eta / \|\ell_k - \ell_n\|^2$ is the path-loss-based interference gain from agent $k$ to agent $n$, $D$ is a direct-link gain factor, $u > 0$ is the utility coefficient, $l > 0$ is the power cost coefficient, and $\sigma^2_{\mathrm{noise}}$ is the noise power. The reward depends on the neighborhood $\mathcal{N}(n)$ through the interference term.

\paragraph{Cost function and constraint}
The cost of agent $n$ quantifies the interference it causes to the primary user:
\begin{equation}
\label{eq:cost}
c_n = a_n \cdot g_{n,u},
\end{equation}
where $g_{n,u} = \beta_0 \|\ell_n - \ell_u\|^{-\alpha_{\mathrm{pl}}}$ is the path-loss gain from agent $n$ to the priamry user, with $\beta_0$ the reference gain and $\alpha_{\mathrm{pl}}$ the path-loss exponent. The global constraint requires the average discounted cost to remain below a threshold~$d$:
$J_c(\pi_\theta) = \frac{1}{N}\sum_{n=1}^N J_{c,n}(\pi_\theta) \leq d.$

\paragraph{Mixing Matrix Construction}
\label{sec:mixing}

We construct the doubly stochastic mixing matrix $W$ using the Metropolis-Hastings rule~\cite{xiao2004fast}:
\begin{equation}
\label{eq:mh_weight}
w_{ij} = 
\begin{cases}
\frac{1}{1 + \max(\deg(i), \deg(j))}, & \text{if } (i,j) \in \mathcal{E},\, i \neq j, \\
1 - \sum_{k \neq i} w_{ik}, & \text{if } i = j, \\
0, & \text{otherwise},
\end{cases}
\end{equation}
where $\deg(i) = |\mathcal{N}(i)| - 1$ is the degree of agent $i$. This construction ensures $W$ is doubly stochastic ($\mathbf{1}^\top W = \mathbf{1}^\top$, $W\mathbf{1} = \mathbf{1}$) and that the spectral gap $1 - \sigma$ (where $\sigma = \|W - \frac{1}{N}\mathbf{1}\mathbf{1}^\top\|_2 < 1$) controls the consensus contraction rate.

\paragraph{Default parameters}
Unless otherwise stated, we use $N = 9$ agents, connectivity radius $R = 0.8$, $P_{\max} = 5$, $E_{\max} = 10$, $\kappa = 1$, harvest probability $p_h = 0.8$, harvest size $h_{\mathrm{size}} = 5$, $D = N$, $u = 1.0$, $l = 0.1$, $\sigma^2_{\mathrm{noise}} = 0.01$, $\eta = 0.1$ (path-loss decay), $\beta_0 = 0.1$, $\alpha_{\mathrm{pl}} = 2.0$, primar location $\ell_u = (0, 0)$, discount factor $\gamma = 0.9$, $K = 5$ rollouts per state.

\subsection{Scalability with Agent Count}
 
We compare networks of $N\in\{9,16,25,40\}$ radios at connectivity radius $R=0.8$ and direct-link gain $D=N$. These runs use an earlier primal--dual implementation with cost-gap tracking and parameter averaging. The policies are tabular for $N=9,16$ and use neural networks for $N=25,40$. 

\begin{figure}[h]
    \centering
    \includegraphics[width=0.48\textwidth]{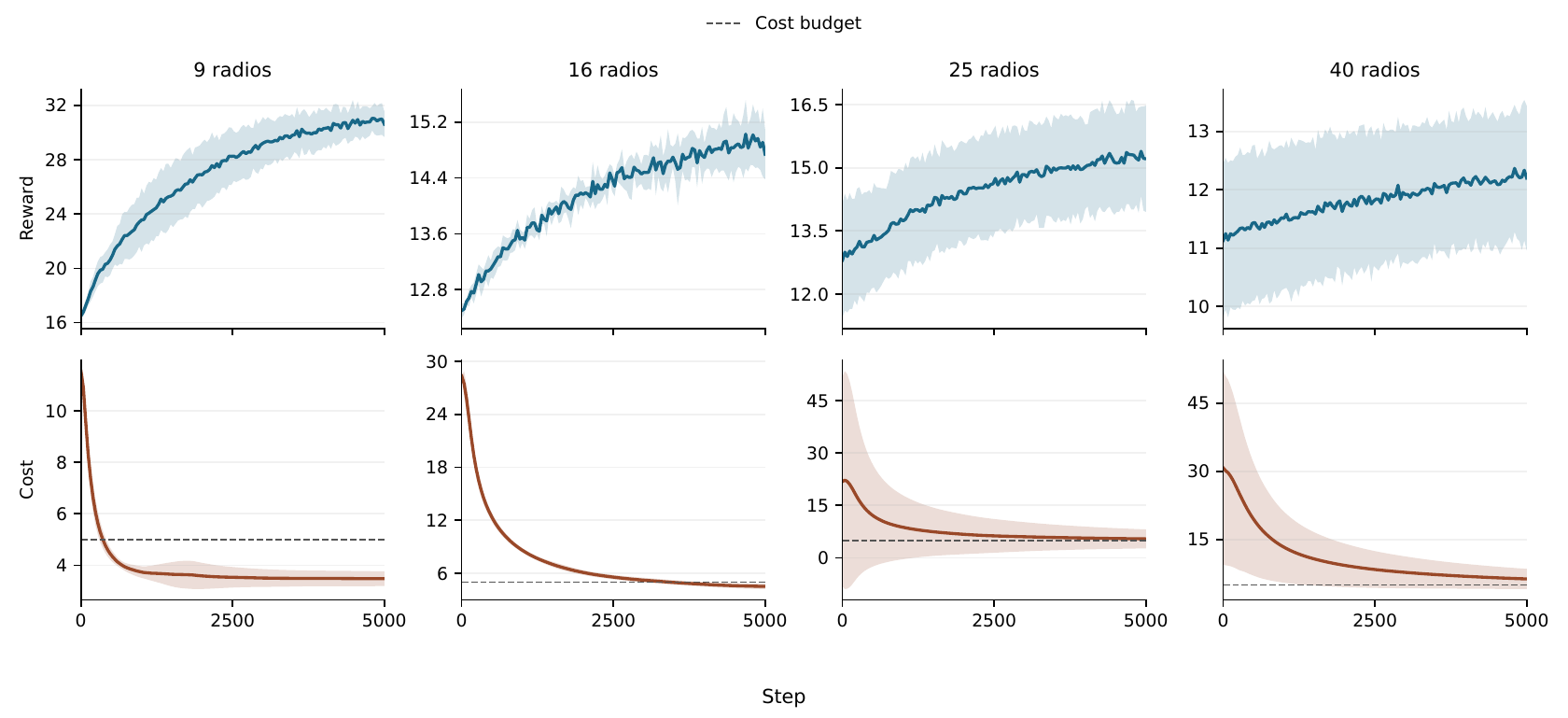}
    \caption{Discounted reward (top) and cost (bottom) per radio for $N=9,16,25,40$ from left to right. Each panel has its own vertical scale. Dashed lines mark the cost budget $d=5$.}
    \label{fig:agent_scaling}
\end{figure}

Figure~\ref{fig:agent_scaling} shows the reward (top row) and cost (bottom row) trajectories for each $N$.
First, the reward decreases with $N$ because more secondary users contribute to the aggregate network throughput as mutual interference intensifies.
Second, the cost constraint becomes progressively harder to satisfy for larger $N$: with more transmitters generating interference to the PU, the initial cost overshoot is more pronounced and the dual variables require more iterations to steer the cost below~$d$.
Despite the increased difficulty, the algorithm successfully converges for all tested values of~$N$, confirming the scalability of the distributed NPG-PD approach.
The consistent convergence behavior across network sizes is a direct consequence of the per-agent update structure and the consensus-based dual mechanism, which inherently distribute the computational and communication load.

\subsection{Effect of Graph Topology}
 
We evaluate the algorithm under four representative graph topologies with $N = 9$ agents: (i)~a $3 \times 3$ grid graph~($G_{\mathrm{grid}}$), (ii)~a ring graph~($G_{\mathrm{ring}}$), (iii)~a random geometric graph~($G_{\mathrm{random}}$), and (iv)~a fully connected graph~($G_{\mathrm{full}}$).

\begin{figure}[h]
    \centering
    \includegraphics[width=0.48\textwidth]{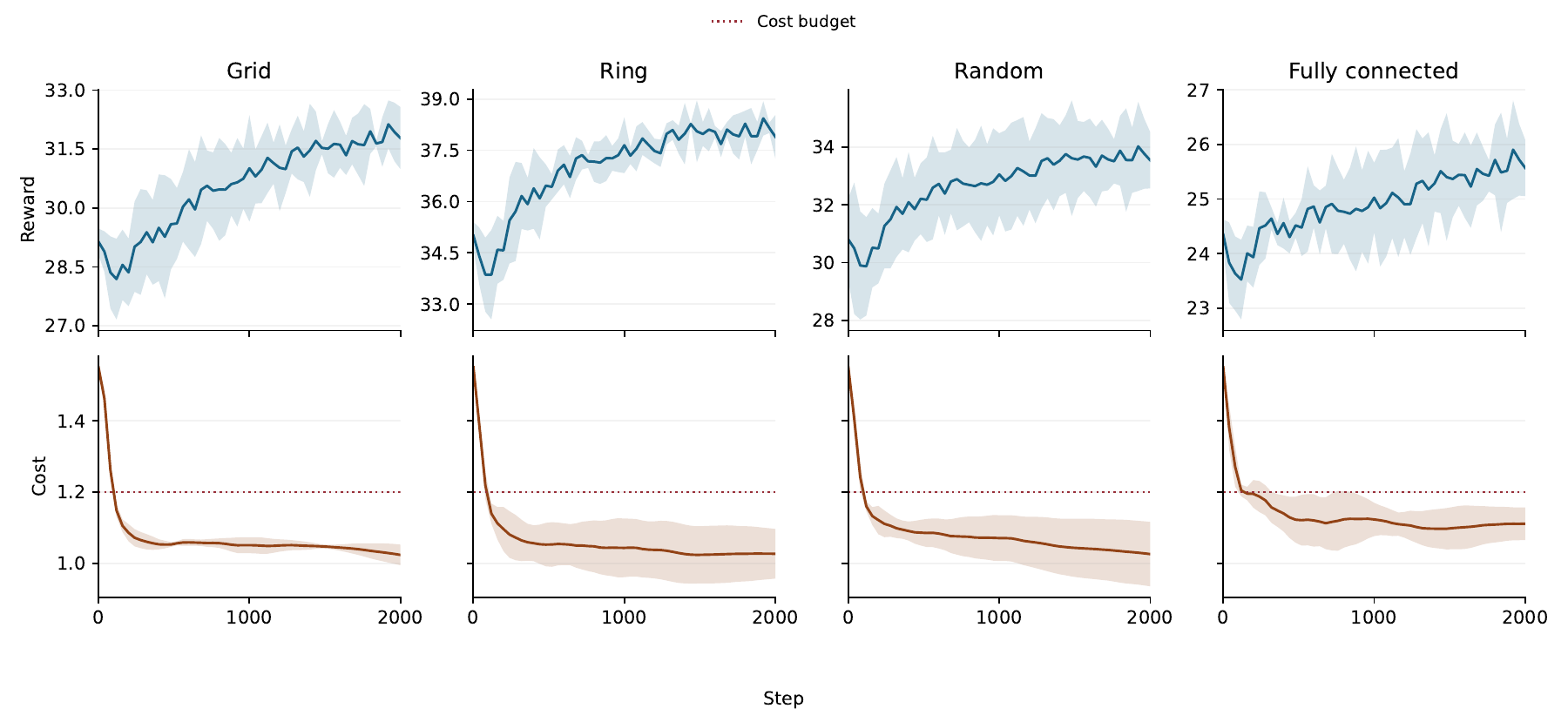}
    \caption{Effect of graph topology on reward (top) and cost (bottom) convergence for $N=9$ agents. From left to right: grid, ring, random geometric, and fully connected graphs. The cost threshold $d$ is set to be $1.2$. The ring topology achieves the highest reward due to reduced mutual interference.}
    \label{fig:topology}
\end{figure}
 
The ring graph, which has the smallest spectral gap and thus the slowest mixing, achieves the highest reward among all topologies.
Each agent has at most two neighbors, resulting in significantly less mutual interference than in denser graphs.
The reduced interference leads to higher per-agent SINR values and, consequently, higher rewards.
The fully connected graph, conversely, achieves the lowest reward because every agent interferes with every other agent, creating the most adverse SINR conditions.
In terms of cost convergence, all four topologies successfully drive the discounted cost below the constraint threshold~$d$.
The fully connected and grid topologies exhibit slightly faster cost convergence, which is consistent with their larger spectral gaps enabling faster dual consensus.
These results suggest that the method can accommodate different network topologies. They also illustrate how the graph affects both the achievable reward through interference and the speed of dual coordination through its spectral gap.

\subsection{Sensitivity to Constraint Threshold}
 
We examine the algorithm's behavior under varying constraint thresholds $d \in \{0.10, 0.15, 0.20, 0.25\}$ using a smaller network configuration.

\begin{figure}[h]
    \centering
    \includegraphics[width=0.48\textwidth]{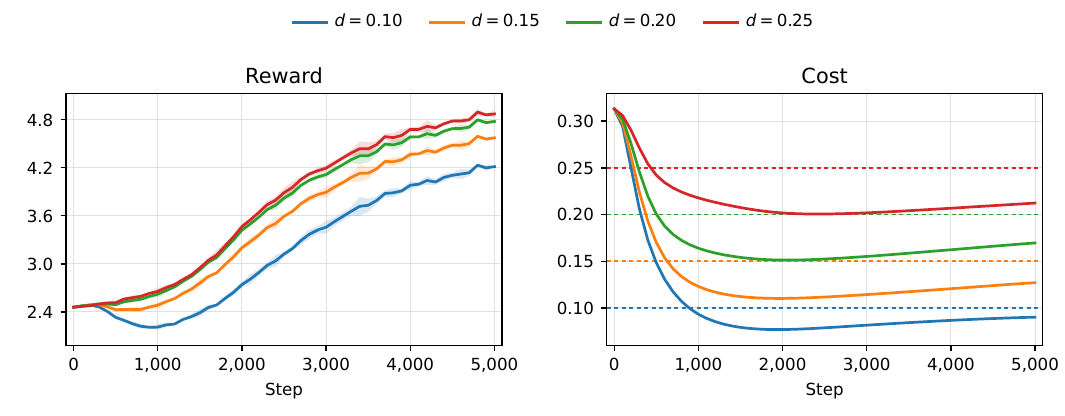}
    \caption{Discounted reward (left) and cost (right) of the episode-level policy mixture under four extremely tight interference budgets. Each dashed line marks the budget for the cost curve of the same color. Higher constraint threshold derives better performance.}
    \label{fig:threshold}
\end{figure}
 
Figure~\ref{fig:threshold} shows the reward~(left) and cost~(right) trajectories.
As expected, a tighter constraint~(smaller~$d$) limits the aggregate transmit power budget, forcing agents to adopt more conservative transmission strategies that yield lower reward.
The monotonic relationship between~$d$ and the achieved reward validates the practical utility of the constraint parameter as a single tuning knob for operators to navigate the throughput-interference trade-off.

The common initial policy exceeded every interference budget in Fig.~\ref{fig:threshold}. Under the tightest budget, reward initially falls as the radios reduce interference and cost falls steeply early in training. Once it crosses below its budget, it stays there even as reward continued to improve and the cost rise modestly from its minimum. At every budget $d$, all output policies remain feasible.

\subsection{Synchronous vs.\ Event-Triggered Communication}
 
\begin{figure}[h]
    \centering
    \includegraphics[width=0.48\textwidth]{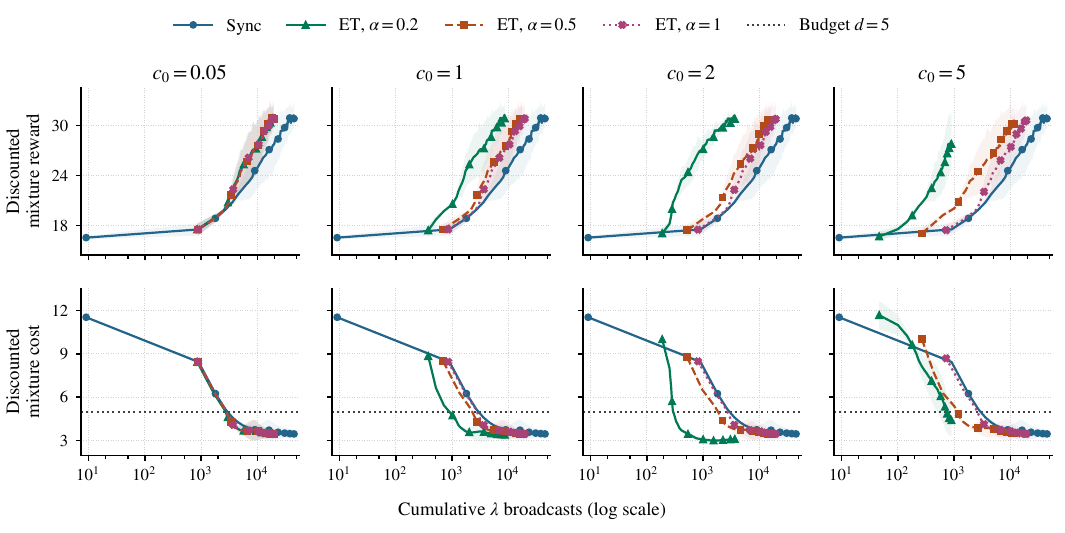}
    \caption{Discounted reward (top) and cost (bottom) versus cumulative multiplier broadcasts on a logarithmic scale. Columns increase $c_0$ from $0.05$ to $1$, $2$, and $5$. Each panel compares three decay exponents with the same synchronous baseline. Dotted horizontal lines mark the cost budget $d=5$.}
\label{fig:et_parameter_ablation}

\end{figure}

We isolate the effect of the event-triggered protocol by comparing the synchronous~(Sync) and event-triggered~(ET) variants on the $N=9$ network and a cost limit $d=5.0$.
Figure~\ref{fig:et_parameter_ablation} plots the discounted reward (top) and the cost (bottom) against the cumulative number of dual broadcasts on a logarithmic axis.

Figure~\ref{fig:et_parameter_ablation} compares three decay exponents $\alpha\in\{0.2,0.5,1\}$ at four threshold coefficients $c_0\in\{0.05,1,2,5\}$. Each configuration uses the same three paired seeds and runs for $5000$ training rounds. The initial tolerance increases from left to right with $c_0$. Within each column, a larger $\alpha$ makes this tolerance decay faster.

At $c_0=0.05$, the three ET curves nearly overlap. At the default decay rate ($\alpha=0.5$), almost all skipped broadcasts occur when the local multiplier and the value its neighbors store are both zero. ET uses fewer broadcasts than Sync and achieves similar final rewards and costs. Under a common limit of half the broadcasts in a full Sync run, ET completes more training rounds and earns a higher reward in every seed pair. Both methods satisfy the cost constraint at their last checkpoints within this limit.

At $c_0=1$ and $2$, the decay rate has a clearer effect on communication. With $\alpha=0.2$, the tolerance stays high for longer, so neighbors reuse earlier multiplier values across more updates. ET then achieves a final mean reward close to that of Sync with substantially fewer broadcasts. Every final policy mixture in these two columns satisfies the cost constraint.

At $c_0=5$, the same slow decay yields the fewest broadcasts, but final reward falls and varies more across seeds. The mean final cost remains below the interference budget.

Therefore, ET converges to essentially the same performance as Sync with comparable final reward and feasible cost, which justifies that the reduction in communication does not sacrifice constraint satisfaction.

\subsection{Summary of Experimental Findings}
 
Our experimental evaluation leads to the following conclusions.
\begin{itemize}
    
    \item \textbf{Scalability.}
    Across the four network sizes, final mean reward per radio decreased as $N$ increased. Final mean cost met the budget for $N=9,16$ and exceeded it for $N=25,40$.
    
    \item \textbf{Topology robustness.}
    Performance is consistent across grid, ring, random geometric, and fully connected graph topologies. The interplay between communication structure and interference structure produces topology-dependent reward levels, but the primal-dual mechanism enforces the cost constraint reliably in all cases.
    
    \item \textbf{Constraint adaptivity.}
    The algorithm automatically adapts to different constraint thresholds~$d$ without requiring re-tuning of hyperparameters, making it practical for real-world deployments where interference limits may vary.

    \item \textbf{Communication efficiency.}
    When performance is measured against the number of broadcasts, the event-triggered variant significantly outperforms the synchronous baseline, achieving higher reward and lower cost at the same communication budget.
    This advantage stems from the ET mechanism's ability to concentrate broadcasts on iterations where dual variables undergo meaningful changes.
 
\end{itemize}

\section{Conclusion}
We have developed a distributed NPG-PD method for local policy learning under an aggregate discounted-cost budget. Conditional affected-component advantages account for the influence of an agent's actions on the team, while projected local-cost innovations coordinate a shared constraint price through scalar neighbor exchanges. A step-size-scaled event trigger permits stale prices without introducing a gradient tracker. The analysis combines stochastic policy estimates, network disagreement, price variation, and active dual projection. With self-local costs and strict feasibility, the improved fixed-batch analysis yields $O(M^{-1/5})$ for squared primal stationarity and output-mixture constraint violation even when reward comparison retains a bounded transfer error. Here $M$ counts conditional rollouts, excluding acquisition of conditional initial states. Extending the analysis to conditional samples obtained from online experience, richer transition coupling, and adaptive trigger schedules remains an important direction.


\appendices

\section{Notation and Auxiliary Identities}
\label{app:notation}

Throughout the appendix, the state and action spaces are finite,
$0\le r_k,c_k\le1$, and $d\in[0,B]$, where $B:=(1-\gamma)^{-1}$.
The transition kernel and the policy factorize as in the problem setting.
Write
\[
\begin{aligned}
d_\rho^\pi(s)
&:=(1-\gamma)\sum_{h=0}^{\infty}\gamma^h
  \Pr_{\rho,\pi}(s^h=s),\\
\mathcal L(\pi,\lambda)
&:=J_r(\pi)-\lambda\bigl(J_c(\pi)-d\bigr).
\end{aligned}
\]
The marginals of $\rho$ and $d_\rho^\pi$ are denoted by $\rho_i$ and
$d_{\rho,i}^\pi$. Neither distribution is assumed to factorize.
We identify $\mathcal L(\theta,\lambda)$ with
$\mathcal L(\pi_\theta,\lambda)$.

Let $\Pi_{\rm dec}$ be the product of the local policy simplices, including
their boundaries. The algorithmic iterates have finite logits almost surely because the initial
logits are finite and every sampled geometric horizon is finite almost
surely. Therefore, every finite iterate assigns positive probability to every
action. 

For each subscript $k$, $J_{\diamond,k}$, $V_{\diamond,k}$,
$Q_{\diamond,k}$, and $A_{\diamond,k}$ denote the corresponding component
of agent $k$. For $\diamond\in\{r,c\}$,
define
\[
\begin{aligned}
\cM(i)&:=\{k:i\in\cN(k)\},\qquad m_i:=|\cM(i)|,\\
\cA_{\diamond,i}^\pi(s_i,a_i)
&:=\frac1N\E_{d_\rho^\pi,\pi}
 \left[\sum_{k\in\cM(i)}A_{\diamond,k}^\pi(s,a)
 \,\middle|\,s_i,a_i\right],\\
\cA_{L,i}^{\pi,\lambda}
&:=\cA_{r,i}^\pi-\lambda\cA_{c,i}^\pi.
\end{aligned}
\]
The conditional advantages $\cA_{\diamond,i}$ are distinct from the
component advantages $A_{\diamond,i}$.

\begin{assumption}[Slater's condition]
\label{ass:app-slater}
Given the initial distribution $\rho$, there exists a strictly feasible product policy $\tilde\pi$ and a constant $\xi>0$ such that $J_c(\tilde\pi)\le d-\xi$.
\end{assumption}

\begin{assumption}
\label{ass:app-main-self-local}
Each component cost satisfies $c_k(s,a)=c_k(s_k,a_k)$.
\end{assumption}

\begin{assumption}
    Let $W\in\mathbb{R}^{N\times N}$ be nonnegative and doubly stochastic, i.e., $\mathbf 1^\top W=\mathbf 1^\top$ and $W\mathbf 1=\mathbf 1$.
Let $J:=\tfrac{1}{N}\mathbf 1\mathbf 1^\top$ and assume the mixing contraction
\(
\beta :=\|W-J\|_2 < 1 .
\) \label{ass:app-doubly_stochastic}
\end{assumption}

The network estimates below use a nonnegative doubly stochastic matrix
$W$ satisfying Assumption \ref{ass:app-doubly_stochastic}.
The projection
radius $\Lambda$ is dependent on the
prescribed horizon $T$.

Based on the algorithm, we have the notation below 
\begin{equation}
\begin{aligned}
\widetilde\lambda^{(t)}&=W\lambda^{b(t)},\\
\theta_i^{(t+1)}&=\theta_i^{(t)}
 +\eta_\pi B\widehat A_{L,i}^{(t)},\\
\lambda_i^{(t+1)}
&=\Proj_{[0,\Lambda]}
 \left(\widetilde\lambda_i^{(t)}
       +\eta_\lambda\widehat g_i^{(t)}\right),\\
\widehat g_i^{(t)}&:=\widehat J_{c,i}^{(t)}-d.
\end{aligned}
\label{eq:appendix-recursions}
\end{equation}

\begin{lemma}
\label{lem:occupancy-support}
For every policy $\pi$,
\[
d_{\rho,i}^\pi(s_i)\ge(1-\gamma)\rho_i(s_i).
\]
For every finite-softmax policy and every retained state
$s_i\in\cS_i$, $d_{\rho,i}^\pi(s_i)>0$.
\end{lemma}

\begin{proof}
For every $\pi\in\Pi_{\rm dec}$,
\begin{align*}
d_{\rho,i}^\pi(s_i)
&\overset{\mathrm{(a)}}{\ge}
(1-\gamma)\Pr_{\rho,\pi}(s_i^0=s_i)
=(1-\gamma)\rho_i(s_i),
\end{align*}
where $\mathrm{(a)}$ retains the $h=0$ term.

Fix a retained state $s_i\in\cS_i$. By reachability, there is a
local path $(x_i^0,u_i^0,\ldots,u_i^{m-1},x_i^m)$ of length
$m\ge0$ such that $x_i^m=s_i$, $\rho_i(x_i^0)>0$, and
$P_i(x_i^{h+1}\mid x_i^h,u_i^h)>0$ for all $0\le h<m$.
For any finite $\theta$,
\begin{align*}
d_{\rho,i}^{\pi_\theta}(s_i)
&\overset{\mathrm{(c)}}{\ge}
(1-\gamma)\gamma^m\Pr_{\rho,\pi_\theta}(s_i^m=s_i)\\
&\overset{\mathrm{(d)}}{\ge}
(1-\gamma)\gamma^m\rho_i(x_i^0)\\[-2pt]
&\qquad{}\times
\prod_{h=0}^{m-1}
\pi_{\theta_i}(u_i^h\mid x_i^h)
P_i(x_i^{h+1}\mid x_i^h,u_i^h)
\overset{\mathrm{(e)}}{>}0.
\end{align*}
Here $\mathrm{(c)}$ retains the $h=m$ term, $\mathrm{(d)}$
retains the probability of the chosen local path, and
$\mathrm{(e)}$ uses $0<\gamma<1$, feasibility of the path,
and positivity of every action probability under $\pi_{\theta_i}$.

Finally, any state visited with positive probability by a comparator
$\pi\in\Pi_{\rm dec}$ is reachable from the support of $\rho_i$
and hence belongs to $\cS_i$.
\end{proof}

\begin{lemma}
\label{lem:value-decomposition}
For $\diamond\in\{r,c\}$,
\[
\begin{aligned}
J_\diamond(\pi)&=\frac1N\sum_kJ_{\diamond,k}(\pi),\\
V_\diamond^\pi(s)&=\frac1N\sum_kV_{\diamond,k}^\pi(s),\\
Q_\diamond^\pi(s,a)&=\frac1N\sum_kQ_{\diamond,k}^\pi(s,a),\\
A_\diamond^\pi(s,a)&=\frac1N\sum_kA_{\diamond,k}^\pi(s,a).
\end{aligned}
\]
For the Lagrangian signal, $A_L^{\pi,\lambda}=A_r^\pi-\lambda A_c^\pi$.
\end{lemma}

\begin{proof}
By the definition of the global signal and linearity of expectation, $Q_\diamond^\pi(s,a)$ is
\begin{align*}
&\E_\pi\!\left[
  \sum_{h\ge0}\gamma^h\frac1N\sum_k
  \diamond_k(s_{\cN(k)}^h,a_{\cN(k)}^h)
  \,\middle|\,s^0=s,a^0=a\right] \\
=&\frac1N\sum_k Q_{\diamond,k}^\pi(s,a).
\end{align*}
Averaging over $a\sim\pi(\cdot\mid s)$ gives the decomposition of
$V_\diamond^\pi(s)$, and then averaging over $s\sim\rho$ gives that
of $J_\diamond(\pi)$. The advantage identity follows from
$A_\diamond^\pi(s,a)=Q_\diamond^\pi(s,a)-V_\diamond^\pi(s)$.
Finally, the constant $\lambda d$ contributes zero advantage, so
$A_L^{\pi,\lambda}=A_r^\pi-\lambda A_c^\pi$.
\end{proof}

\begin{lemma}
\label{lem:centering}
For every finite-softmax product policy,
\[
\sum_{a_i}\pi_i(a_i\mid s_i)
\cA_{\diamond,i}^\pi(s_i,a_i)=0,
\qquad \diamond\in\{r,c,L\}.
\]
\end{lemma}

\begin{proof}
Fix $\diamond\in\{r,c\}$. For each component $k$,
\[
\E_{d_\rho^\pi,\pi}\!\left[A_{\diamond,k}^\pi(s,a)\mid s\right]
=\sum_a\pi(a\mid s)Q_{\diamond,k}^\pi(s,a)
 -V_{\diamond,k}^\pi(s)=0.
\]
Since $a_i$ is sampled by $\pi_i(\cdot\mid s_i)$, the
definition of $\cA_{\diamond,i}^\pi$ and the tower property give
\begin{align*}
&\sum_{a_i}\pi_i(a_i\mid s_i)\cA_{\diamond,i}^\pi(s_i,a_i)\\
&\quad=\frac1N\sum_{k\in\cM(i)}
\E_{d_\rho^\pi,\pi}\!\left[A_{\diamond,k}^\pi(s,a)\mid s_i\right]
=0,
\end{align*}
where the last equality follows by conditioning first on $s$.
For fixed $\lambda$, the same identity follows from
$\cA_{L,i}^{\pi,\lambda}=\cA_{r,i}^\pi-\lambda\cA_{c,i}^\pi$.
\end{proof}

\begin{lemma}
\label{lem:statewise-eg}
Let $q$ have full support on a finite set, let $\eta>0$, and define
$q^+(a)=q(a)e^{\eta z(a)}/\sum_bq(b)e^{\eta z(b)}$.
For every probability vector $p$,
\begin{equation}
\ip{p-q}{z}
\le\frac{\KL(p\|q)-\KL(p\|q^+)}{\eta}
       +\frac\eta2\|z\|_\infty^2.
\label{eq:statewise-eg}
\end{equation}
\end{lemma}

\begin{proof}
Writing $Z=\sum_bq(b)e^{\eta z(b)}$, direct substitution gives
\[
\KL(p\|q)-\KL(p\|q^+)=\eta\ip{p}{z}-\log Z.
\]
For $A\sim q$, the range of $z(A)$ has length at most
$2\|z\|_\infty$. Hoeffding's lemma therefore yields
\[
\log Z\le\eta\ip{q}{z}+\frac{\eta^2}{2}\|z\|_\infty^2.
\]
Combining the two inequalities proves the claim.
\end{proof}

\section{Local Policy Gradients}
\label{app:local-gradients}

\begin{lemma}
\label{lem:pg-decomp}
Let $\psi_i(s_i,a_i):=\nabla_{\theta_i}\log\pi_{\theta_i}(a_i\mid s_i)$.
For $\diamond\in\{r,c\}$,
\begin{equation}
\nabla_{\theta_i}J_\diamond(\pi_\theta)
=B\E_{d_{\rho,i}^{\pi_\theta},\pi_{\theta_i}}
 \left[\psi_i\cA_{\diamond,i}^{\pi_\theta}\right].
\label{eq:policy-gradient-decomposition}
\end{equation}
Consequently,
\[
\nabla_{\theta_i}\mathcal L(\theta,\lambda)
=B\E_{d_{\rho,i}^{\pi_\theta},\pi_{\theta_i}}
 \left[\psi_i\cA_{L,i}^{\pi_\theta,\lambda}\right].
\]
\end{lemma}

\begin{proof}
The subsystem indexed by $\cN(k)$ evolves independently of policy
parameters outside that neighborhood. Its initial marginal is fixed.
Thus $\nabla_{\theta_i}J_{\diamond,k}=0$ when $i\notin\cN(k)$, even
when the initial states are correlated. For the remaining components,
the policy-gradient identity gives
\[
\nabla_{\theta_i}J_{\diamond,k}
=B\E_{d_\rho^{\pi_\theta},\pi_\theta}
 [\psi_i(s_i,a_i)A_{\diamond,k}^{\pi_\theta}(s,a)].
\]
Summing these identities and conditioning on $(s_i,a_i)$ yields
\[
\begin{aligned}
\nabla_{\theta_i}J_\diamond
&=\frac BN\E\left[\psi_i
                  \sum_{k\in\cM(i)}A_{\diamond,k}^{\pi_\theta}\right]\\
&=B\E\left[\psi_i\,
 \E\left[\frac1N\sum_{k\in\cM(i)}A_{\diamond,k}^{\pi_\theta}
             \,\middle|\,s_i,a_i\right]\right].
\end{aligned}
\]
Subtracting $\lambda$
times the cost identity from the reward identity proves the final
assertion.
\end{proof}

\begin{lemma}
\label{lem:natural-gradient}
Every solution of
$F_i(\theta)w_i=\nabla_{\theta_i}\mathcal L(\theta,\lambda)$ satisfies
\begin{equation}
w_i(s_i,\cdot)
=B\cA_{L,i}^{\pi_\theta,\lambda}(s_i,\cdot)+b_i(s_i)\1,
\label{eq:natural-gradient-family}
\end{equation}
where $b_i(s_i)$ is arbitrary. All such solutions induce the same
softmax policy update.
\end{lemma}

\begin{proof}
Fix a retained state $s_i$ and write
\[
p:=\pi_{\theta_i}(\cdot\mid s_i),\qquad
u:=\cA_{L,i}^{\pi_\theta,\lambda}(s_i,\cdot),\qquad
d_i:=d_{\rho,i}^{\pi_\theta}(s_i).
\]
Let $e_{a_i}$ denote the unit vector corresponding to action $a_i$.
Differentiating the log-softmax gives, for each $b\in\cA_i$,
\[
\frac{\partial\log\pi_{\theta_i}(a_i\mid s_i)}
     {\partial\theta_i(s_i,b)}
=\mathbf{1}_{\{b=a_i\}}-p(b).
\]
Thus the $s_i$-block of the score $\psi_i(s_i,a_i)$ is $e_{a_i}-p$.
All other state blocks are zero because
$\pi_{\theta_i}(a_i\mid s_i)$ depends only on $\theta_i(s_i,\cdot)$.
Hence $F_i(\theta)=\E[\psi_i\psi_i^\top]$ is block diagonal across
local states, with $s_i$-block
\begin{align*}
F_i(s_i)
&=d_i\sum_{a_i}p(a_i)(e_{a_i}-p)(e_{a_i}-p)^\top\\
&=d_i\left(\sum_{a_i}p(a_i)e_{a_i}e_{a_i}^\top-pp^\top\right)\\
&=d_i\bigl(\diag(p)-pp^\top\bigr),
\end{align*}
where the second equality uses $\sum_{a_i}p(a_i)e_{a_i}=p$.

Let $g_i(s_i)$ denote the corresponding block of
$\nabla_{\theta_i}\mathcal L(\theta,\lambda)$.
By Lemma~\ref{lem:pg-decomp},
\begin{align*}
g_i(s_i)
&=Bd_i\sum_{a_i}p(a_i)(e_{a_i}-p)u(a_i)\\
&=Bd_i\left(\diag(p)u-p\sum_{a_i}p(a_i)u(a_i)\right)\\
&=Bd_i\bigl(\diag(p)-pp^\top\bigr)u
=B F_i(s_i)u.
\end{align*}
Therefore $w_i(s_i,\cdot)$ solves the statewise system exactly when
$x:=w_i(s_i,\cdot)-Bu$ satisfies $F_i(s_i)x=0$.

To identify these $x$, take the coordinate corresponding to
$b\in\cA_i$:
\[
[F_i(s_i)x](b)
=d_i p(b)\bigl(x(b)-p^\top x\bigr).
\]
Lemma~\ref{lem:occupancy-support} gives $d_i>0$, and finite logits
give $p(b)>0$ for every $b$. Thus $F_i(s_i)x=0$ if and only if
$x(b)=p^\top x$ for every $b$. Since $p^\top\1=1$, these are
precisely the constant vectors $x=b_i(s_i)\1$. This proves
\eqref{eq:natural-gradient-family} for every retained state.

Finally, let $\theta_i^+=\theta_i+\eta_\pi w_i$. Substituting
$w_i(s_i,\cdot)=Bu+b_i(s_i)\1$ into the softmax update yields
\begin{align*}
\pi_{\theta_i^+}(a_i\mid s_i)
&=\frac{p(a_i)\exp\bigl(\eta_\pi[Bu(a_i)+b_i(s_i)]\bigr)}
        {\sum_b p(b)\exp\bigl(\eta_\pi[Bu(b)+b_i(s_i)]\bigr)}\\
&=\frac{p(a_i)\exp\bigl(\eta_\pi B u(a_i)\bigr)}
        {\sum_b p(b)\exp\bigl(\eta_\pi B u(b)\bigr)}.
\end{align*}
The factor $\exp(\eta_\pi b_i(s_i))$ cancels, so every solution
induces the same updated policy.
\end{proof}

\section{Conditional Rollout Estimates}
\label{app:sampling}

Let $\cF_t$ contain the iterates and broadcast decisions before the
fresh samples of round $t$. For a local pair $(s_i,a_i)$, the action-value
sampler first draws $(s_{-i},a_{-i})$ from the conditional law induced by
$s\sim d_\rho^{\pi^{(t)}}$ and $a\sim\pi^{(t)}(\cdot\mid s)$, given
$(s_i,a_i)$. It then continues with $\pi^{(t)}$ from this state--action
pair for an independent geometric horizon. Reward and cost are recorded
on the same trajectory. Each table entry averages $K$ conditionally
independent copies. 

Write
\[
\begin{aligned}
\mathcal Q_{\diamond,i}^{\pi}(s_i,a_i)
&:=\frac1N\E\left[\sum_{k\in\cM(i)}Q_{\diamond,k}^{\pi}(s,a)
                       \,\middle|\,s_i,a_i\right],\\
\mathcal V_{\diamond,i}^{\pi}(s_i)
&:=\sum_{a_i}\pi_i(a_i\mid s_i)
                   \mathcal Q_{\diamond,i}^{\pi}(s_i,a_i).
\end{aligned}
\]
The product action law implies that the conditional distribution of
$s_{-i}$ given $(s_i,a_i)$ does not depend on $a_i$. It follows that
$\mathcal Q_{\diamond,i}^{\pi}-\mathcal V_{\diamond,i}^{\pi}
=\cA_{\diamond,i}^{\pi}$. 

The component cost estimator $\widehat J_{c,i}^{(t)}$ uses $K$ fresh
geometric-horizon trajectories initialized from $\rho$. Set
\[
\begin{aligned}
u_K&:=1+\frac{1+\gamma}{K},\\
\kappa_{SA}&:=\sum_i|\cS_i||\cA_i|\left(\frac{m_i}{N}\right)^2,
\qquad
\kappa_A:=\sum_i|\cA_i|\left(\frac{m_i}{N}\right)^2.
\end{aligned}
\]

\begin{lemma}
\label{lem:geom}
Suppose $|X_h|\le b$ and the geometric horizon $H$ is independent of the
trajectory conditional on the fixed policy and initial condition, with
$\Pr(H>h)=\gamma^h$. Then
\[
\begin{aligned}
\E\left[\sum_{h=0}^{H-1}X_h\right]
&=\E\left[\sum_{h=0}^{\infty}\gamma^hX_h\right],\\
\E\left[\left(\sum_{h=0}^{H-1}X_h\right)^2\right]
&\le b^2(1+\gamma)B^2.
\end{aligned}
\]
\end{lemma}

\begin{proof}
Since $\sum_{h\ge0}\E[b\1\{H>h\}]=bB$, Fubini's theorem and
independence give
\[
\E\left[\sum_{h=0}^{H-1}X_h\right]
=\sum_{h\ge0}\E[X_h\1\{H>h\}]
=\sum_{h\ge0}\gamma^h\E[X_h].
\]
Also $|\sum_{h=0}^{H-1}X_h|\le bH$. The geometric law on
$\{1,2,\ldots\}$ has $\E[H]=B$ and
$\operatorname{Var}(H)=\gamma B^2$, so
$\E[H^2]=(1+\gamma)B^2$.
\end{proof}

\begin{lemma}
\label{lem:app-sampling-moments}
The estimators satisfy
\begin{equation}
\begin{aligned}
\E[\widehat A_{L,i}^{(t)}\mid\cF_t]
&=\cA_{r,i}^{\pi^{(t)}}
-\widetilde\lambda_i^{(t)}\cA_{c,i}^{\pi^{(t)}},\\
\E[\widehat J_{c,i}^{(t)}\mid\cF_t]
&=J_{c,i}(\pi^{(t)}).
\end{aligned}
\label{eq:app-A-unbiased}
\end{equation}
For the vector of all advantage-table entries and the vector of local
cost gaps,
\begin{equation}
\begin{aligned}
\E[\|\widehat A_L^{(t)}\|_2^2\mid\cF_t]
&\le4(1+\Lambda)^2B^2u_K\kappa_{SA},\\
\frac1N\E[\|\widehat g^{(t)}\|_2^2\mid\cF_t]
&\le B^2u_K.
\end{aligned}
\label{eq:sampling-second-moments}
\end{equation}
Moreover, for any $\cF_t$-measurable probability distributions $q_i$ on
$\cS_i$,
\begin{equation}
\E\left[\sum_i\E_{s_i\sim q_i}
 \|\widehat A_{L,i}^{(t)}(s_i,\cdot)\|_\infty^2
 \,\middle|\,\cF_t\right]
\le4(1+\Lambda)^2B^2u_K\kappa_A.
\label{eq:uniform-state-sampling}
\end{equation}
\end{lemma}

\begin{proof}
Fix $i,t,s_i,a_i$. The one-stage signal in the sampled Lagrangian return is
\[
\ell_i^{(t)}(s,a)
=\frac1N\sum_{k\in\cM(i)}
 \bigl(r_k(s,a)-\widetilde\lambda_i^{(t)}c_k(s,a)\bigr).
\]
Because the mixed multiplier lies in $[0,\Lambda]$,
$|\ell_i^{(t)}|\le b_i:=(1+\Lambda)m_i/N$.
For one return $Y$, Lemma~\ref{lem:geom} gives the required conditional
action value, $|\E[Y\mid\cF_t]|\le b_iB$, and
$\E[Y^2\mid\cF_t]\le b_i^2(1+\gamma)B^2$. Thus
\[
\begin{aligned}
\E[|\widehat Q_{L,i}^{(t)}(s_i,a_i)|^2\mid\cF_t]
&=(\E[Y\mid\cF_t])^2+\frac{\operatorname{Var}(Y\mid\cF_t)}{K}\\
&\le b_i^2B^2u_K.
\end{aligned}
\]
The policy-averaged baseline is unbiased and has the same second-moment
bound by Jensen's inequality. Therefore
\[
\begin{aligned}
\E[|\widehat A_{L,i}^{(t)}(s_i,a_i)|^2\mid\cF_t]
&\le2\E[|\widehat Q_{L,i}^{(t)}(s_i,a_i)|^2\mid\cF_t]\\
&\quad+2\E[|\widehat V_{L,i}^{(t)}(s_i)|^2\mid\cF_t]\\
&\le4b_i^2B^2u_K.
\end{aligned}
\]
Summing over the tables gives the first bound in
\eqref{eq:sampling-second-moments}. Since the baseline is a convex
combination of action-value entries,
\[
\|\widehat A_{L,i}^{(t)}(s_i,\cdot)\|_\infty^2
\le4\sum_{a_i}|\widehat Q_{L,i}^{(t)}(s_i,a_i)|^2.
\]
Taking conditional expectation, averaging over $q_i$, and summing over
$i$ proves \eqref{eq:uniform-state-sampling}.

For the cost estimate, Lemma~\ref{lem:geom} gives unbiasedness and
variance at most $(1+\gamma)B^2/K$. Since $J_{c,i}$ and $d$ both lie in
$[0,B]$,
\[
\begin{aligned}
\E[(\widehat J_{c,i}^{(t)}-d)^2\mid\cF_t]
&=\operatorname{Var}(\widehat J_{c,i}^{(t)}\mid\cF_t)
 +(J_{c,i}(\pi^{(t)})-d)^2\\
&\le B^2u_K.
\end{aligned}
\]
Averaging over $i$ gives the remaining bound.
\end{proof}

\section{Lagrangian Smoothness}
\label{app:smoothness}

Set $s_{\max}:=\max_i|\cS_i|$ and $a_s:=4s_{\max}-2$.

\begin{lemma}
\label{lem:fb-occupancy}
For finite logits $\theta,\theta'$ and
$D:=\|\theta'-\theta\|_\infty$, every retained local state satisfies
\begin{equation}
\begin{aligned}
 \frac{d_{\rho,i}^{\pi_{\theta'}}(s_i)}
      {d_{\rho,i}^{\pi_\theta}(s_i)}
 &\le e^{4D(|\cS_i|-1)},\\
 \frac{d_{\rho,i}^{\pi_{\theta'}}(s_i)\pi_{\theta'_i}(a_i\mid s_i)}
      {d_{\rho,i}^{\pi_\theta}(s_i)\pi_{\theta_i}(a_i\mid s_i)}
 &\le e^{a_sD}.
\end{aligned}
\label{eq:fb-occupancy-ratios}
\end{equation}
Moreover, $v^\top F(\theta')v\le e^{a_sD}v^\top F(\theta)v$ for every $v$.
\end{lemma}

\begin{proof}
Fix $i$ and write $n_i:=|\cS_i|$, $p:=\pi_{\theta_i}$,
$p':=\pi_{\theta'_i}$, $d_i:=d_{\rho,i}^{\pi_\theta}$, and
$d_i':=d_{\rho,i}^{\pi_{\theta'}}$. Let
$\delta_i(s_i,a_i):=\theta'_i(s_i,a_i)-\theta_i(s_i,a_i)$.
By the softmax formula,
\[
\frac{p'(a_i\mid s_i)}{p(a_i\mid s_i)}
=\frac{\exp(\delta_i(s_i,a_i))}
       {\sum_b p(b\mid s_i)\exp(\delta_i(s_i,b))}.
\]
Since $|\delta_i(s_i,b)|\le D$,
\[
e^{-2D}p(a_i\mid s_i)
\le p'(a_i\mid s_i)
\le e^{2D}p(a_i\mid s_i).
\]

The local transition matrix under $p$ has entries
\[
P_i^p(x,y)=\sum_{a_i}p(a_i\mid x)P_i(y\mid x,a_i).
\]
Multiplying the policy bounds by $P_i(y\mid x,a_i)$ and summing
over $a_i$ gives
$e^{-2D}P_i^p(x,y)\le P_i^{p'}(x,y)\le e^{2D}P_i^p(x,y)$.
Define the reset matrices
\[
K:=\gamma P_i^p+(1-\gamma)\1\rho_i^\top,\qquad
K':=\gamma P_i^{p'}+(1-\gamma)\1\rho_i^\top.
\]
The reset term is the same for both matrices, so
\[
e^{-2D}K(x,y)\le K'(x,y)\le e^{2D}K(x,y).
\]
The discounted occupancy recursion gives
\[
d_i^\top=(1-\gamma)\rho_i^\top+\gamma d_i^\top P_i^p
        =d_i^\top K,
\]
and likewise $(d_i')^\top=(d_i')^\top K'$. 

For $x\in\cS_i$, let $\mathcal T_x$ be the set of directed spanning
trees oriented toward $x$ in the common support of $K$ and $K'$.
By the Markov chain tree theorem,
\[
\tau_K(x):=\sum_{\mathcal T\in\mathcal T_x}
            \prod_{(y,z)\in\mathcal T}K(y,z),
\qquad
d_i(x)=\frac{\tau_K(x)}{\sum_y\tau_K(y)},
\]
with the same formula for $K'$ and $d_i'$. Each tree has $n_i-1$
edges. Multiplying the entrywise bounds along each tree and summing
over $\mathcal T_x$ yields
\[
e^{-2D(n_i-1)}\tau_K(x)
\le \tau_{K'}(x)
\le e^{2D(n_i-1)}\tau_K(x).
\]
Applying the upper bound at $x$ and the lower bound to the
normalizing sum gives
\[
\frac{d_i'(x)}{d_i(x)}
=\frac{\tau_{K'}(x)}{\tau_K(x)}
 \frac{\sum_y\tau_K(y)}{\sum_y\tau_{K'}(y)}
\le e^{4D(n_i-1)}.
\]
Combining this with the softmax ratio gives the state--action bound
\[
\frac{d_i'(s_i)p'(a_i\mid s_i)}
     {d_i(s_i)p(a_i\mid s_i)}
\le e^{[4(n_i-1)+2]D}
\le e^{a_sD}.
\]

Finally, the statewise softmax Fisher block is
$d_i(s_i)(\diag(p_s)-p_sp_s^\top)$, where
$p_s:=p(\cdot\mid s_i)$. Its quadratic form is
$d_i(s_i)\operatorname{Var}_{p_s}(v_i(s_i,\cdot))$.
Write $p_s':=p'(\cdot\mid s_i)$ and
$\bar v_i(s_i):=\sum_{a_i}p_s(a_i)v_i(s_i,a_i)$.
Since the mean minimizes the expected squared deviation,
\begin{align*}
&d_i'(s_i)\operatorname{Var}_{p_s'}(v_i(s_i,\cdot))\\
&\quad\le
  \sum_{a_i}d_i'(s_i)p_s'(a_i)
  \bigl(v_i(s_i,a_i)-\bar v_i(s_i)\bigr)^2\\
&\quad\le
  e^{a_sD}\sum_{a_i}d_i(s_i)p_s(a_i)
  \bigl(v_i(s_i,a_i)-\bar v_i(s_i)\bigr)^2\\
&\quad=
  e^{a_sD}d_i(s_i)\operatorname{Var}_{p_s}(v_i(s_i,\cdot)).
\end{align*}
Summing over local states and agents gives
$v^\top F(\theta')v\le e^{a_sD}v^\top F(\theta)v$.
\end{proof}

\begin{lemma}
\label{lem:fb-curvature}
Under Assumption \ref{ass:app-main-self-local}, there is a finite $C_H$, independent
of $\theta,\lambda,T$, such that
for finite $\theta,\theta'$, $\lambda\ge0$, and every direction $v$,
\begin{equation}
\begin{aligned}
 &|v^\top\nabla_\theta^2\mathcal L(\theta',\lambda)v|\\
 &\quad\le C_H e^{a_s\|\theta'-\theta\|_\infty/2}
       \bigl(1+\sqrt{\mathfrak S(\theta,\lambda)}\bigr)
       \|v\|_\infty^2.
\end{aligned}
\label{eq:fb-curvature}
\end{equation}
\end{lemma}

\begin{proof}
Fix $\pi=\pi_\theta$, $\pi'=\pi_{\theta'}$, and
$u=r-\lambda A_c^\pi$. Apply the performance-difference identity
to $c$. For every policy $\widetilde\pi$,
\begin{equation}
\begin{aligned}
 J_u(\widetilde\pi)
 &=J_r(\widetilde\pi)
   -\lambda\bigl(J_c(\widetilde\pi)-J_c(\pi)\bigr)\\
 &=\mathcal L(\widetilde\pi,\lambda)+\lambda(J_c(\pi)-d).
\end{aligned}
\label{eq:fb-frozen-identity}
\end{equation}

Set $A_i=\cA_{L,i}^{\pi,\lambda}$ and $R_0=1+B\bar m$.
Use $A_c^\pi=\sum_i\cA_{c,i}^\pi$ from
Lemma~\ref{lem:explicit-transfer} to write
\begin{align*}
 u&=r-\sum_i\cA_{r,i}^\pi+\sum_i A_i,\\
 \Big\|r-\sum_i\cA_{r,i}^\pi\Big\|_\infty
 &\le 1+\sum_i\frac{Bm_i}{N}=R_0.
\end{align*}
Apply $(\sum_i A_i)^2\le N\sum_i A_i^2$ and the local occupancy
bound \eqref{eq:fb-occupancy-ratios}, with
$D=\|\theta'-\theta\|_\infty$ and
$\nu_i^\pi(s_i,a_i)=d_{\rho,i}^\pi(s_i)\pi_i(a_i\mid s_i)$:
\begin{equation}
\begin{aligned}
 \E_{d_\rho^{\pi'},\pi'}u^2
 &\le 2R_0^2+2N\sum_i\E_{\nu_i^{\pi'}}A_i^2\\
 &\le 2R_0^2+2Ne^{a_sD}\sum_i\E_{\nu_i^\pi}A_i^2\\
 &=2R_0^2+2Ne^{a_sD}\mathfrak S(\theta,\lambda).
\end{aligned}
\label{eq:fb-frozen-second-moment}
\end{equation}

Let $\pi_z=\pi_{\theta'+zv}$. For fixed $s_i$, put
$p_z=\pi_{z,i}(\cdot\mid s_i)$ and $w=v_i(s_i,\cdot)$.
Differentiate the log softmax:
\[
 \partial_z\log p_z(a_i)=w(a_i)-\E_{p_z}w,\qquad
 -\partial_z^2\log p_z(a_i)=\operatorname{Var}_{p_z}(w).
\]
For a trajectory $\tau_h=(s^0,a^0,\ldots,s^h,a^h)$ of positive
probability $P_z(\tau_h)$, set
\[
 M_h(z)=\partial_z\log P_z(\tau_h),\qquad
 Q_h(z)=-\partial_z^2\log P_z(\tau_h).
\]
Sum the local derivatives over the $N(h+1)$ decisions:
\[
\begin{aligned}
 |M_h(z)|&\le 2N(h+1)\|v\|_\infty,\\
 0\le Q_h(z)&\le N(h+1)\|v\|_\infty^2,\\
 \partial_z^2 P_z(\tau_h)
 &=P_z(\tau_h)\bigl(M_h(z)^2-Q_h(z)\bigr),\\
 |M_h(z)^2-Q_h(z)|&\le 5N^2(h+1)^2\|v\|_\infty^2.
\end{aligned}
\]

Write $u_h=u(s^h,a^h)$. Use $\|u\|_\infty<\infty$ and
$\sum_{h\ge0}\gamma^h(h+1)^2<\infty$ to differentiate the
discounted sum twice. Set $M_h=M_h(0)$, $Q_h=Q_h(0)$, and
$C_{4,\gamma}=\sum_{h\ge0}\gamma^h(h+1)^4$. By
\eqref{eq:fb-frozen-identity} and Cauchy--Schwarz,
\begin{equation}
\begin{aligned}
 &|v^\top\nabla_\theta^2\mathcal L(\theta',\lambda)v|\\
 &\quad=\Big|\sum_{h\ge0}\gamma^h
      \E_{\rho,\pi'}[u_h(M_h^2-Q_h)]\Big|\\
 &\quad\le 5N^2\|v\|_\infty^2
      \sum_{h\ge0}\gamma^h(h+1)^2\E_{\rho,\pi'}|u_h|\\
 &\quad\le 5N^2\|v\|_\infty^2
      \sqrt{C_{4,\gamma}\sum_{h\ge0}\gamma^h\E_{\rho,\pi'}u_h^2}\\
 &\quad=5N^2\sqrt{BC_{4,\gamma}}\,\|v\|_\infty^2
      \sqrt{\E_{d_\rho^{\pi'},\pi'}u^2}.
\end{aligned}
\label{eq:fb-trajectory-hessian}
\end{equation}

Take square roots in \eqref{eq:fb-frozen-second-moment} and use
$e^{a_sD/2}\ge1$:
\[
\begin{aligned}
 \sqrt{\E_{d_\rho^{\pi'},\pi'}u^2}
 &\le \sqrt{2}\bigl(R_0+\sqrt N\,e^{a_sD/2}
                    \sqrt{\mathfrak S(\theta,\lambda)}\bigr)\\
 &\le \sqrt{2}(R_0+\sqrt N)e^{a_sD/2}
       \bigl(1+\sqrt{\mathfrak S(\theta,\lambda)}\bigr).
\end{aligned}
\]
Substitute into \eqref{eq:fb-trajectory-hessian} to obtain
\eqref{eq:fb-curvature} with
\[
 C_H=5N^2\sqrt{2BC_{4,\gamma}}\,(R_0+\sqrt N).
\]
\end{proof}

At iteration $t$, write
\[
\begin{aligned}
\bar\lambda_t&:=\frac1N\1^\top\lambda^{(t)},\quad
\delta^{(t)}:=\widetilde\lambda^{(t)}-\bar\lambda_t\1,\\
\end{aligned}
\]

Set
\[
\mathcal D_T^2:=\frac1T\sum_{t=0}^{T-1}\E\|\delta^{(t)}\|_2^2,
\qquad
\mathcal V_T:=\sum_{t=0}^{T-1}\E|\bar\lambda_{t+1}-\bar\lambda_t|.
\]

\section{Network Disagreement and Multiplier Variation}
\label{app:network}

Define
\[
\begin{aligned}
e^{(t)}&:=\lambda^{b(t)}-\lambda^{(t)},\\
\Delta_t&:=\left(\E\|(I-J)\lambda^{(t)}\|_2^2\right)^{1/2},
\qquad
\bar\sigma_T:=\frac1T\sum_{t=0}^{T-1}\sigma_t.
\end{aligned}
\]
The broadcast rule gives $\|e^{(t)}\|_\infty\le\sigma_t$ and
$\|e^{(t)}\|_2\le\sqrt N\sigma_t$.

\begin{lemma}
\label{lem:proj-disagreement}
For componentwise projection onto a common interval,
\[
\|(I-J)\Proj_{[0,\Lambda]}(x)\|_2
\le\|(I-J)x\|_2,\qquad x\in\R^N.
\]
\end{lemma}

\begin{proof}
For every $y\in\R^N$,
\[
\|(I-J)y\|_2^2=\frac1{2N}\sum_{i,j}(y_i-y_j)^2.
\]
$|\Proj(x_i)-\Proj(x_j)|\le|x_i-x_j|$ to each pair proves the claim.
\end{proof}

\begin{lemma}
\label{lem:mult-disagreement}
For all $t\ge0$,
\[
\Delta_{t+1}
\le\beta\Delta_t+\beta\sqrt N\sigma_t
       +\eta_\lambda\sqrt N B\sqrt{u_K}.
\]
Consequently,
\begin{equation}
\begin{aligned}
\Delta_t\le{}&\beta^t\Delta_0
 +\frac{\eta_\lambda\sqrt N B\sqrt{u_K}}{1-\beta}
+\beta\sqrt N\sum_{k=0}^{t-1}\beta^{t-1-k}\sigma_k,
\end{aligned}
\label{eq:delta-solved}
\end{equation}
and
\begin{equation}
\begin{aligned}
\frac1T\sum_{t=0}^{T-1}\Delta_t
\le{}&\frac{\Delta_0}{T(1-\beta)}
 +\frac{\eta_\lambda\sqrt N B\sqrt{u_K}}{1-\beta}
+\frac{\beta\sqrt N}{1-\beta}\bar\sigma_T.
\end{aligned}
\label{eq:delta-average}
\end{equation}
\end{lemma}

\begin{proof}
Apply Lemma~\ref{lem:proj-disagreement} to the vector
$W\lambda^{b(t)}+\eta_\lambda\widehat g^{(t)}$.
Since $JW=WJ=J$,
\[
(I-J)W\lambda^{b(t)}
=(W-J)(I-J)\lambda^{(t)}+(W-J)e^{(t)}.
\]
Thus
\[
\begin{aligned}
\|(I-J)\lambda^{(t+1)}\|_2
\le{}&\beta\|(I-J)\lambda^{(t)}\|_2
       +\beta\sqrt N\sigma_t\\
&+\eta_\lambda\|(I-J)\widehat g^{(t)}\|_2.
\end{aligned}
\]
Taking the $L_2$ norm over the algorithmic randomness, using Minkowski's
inequality and \eqref{eq:sampling-second-moments}, proves the recursion.
Iteration gives \eqref{eq:delta-solved}. Finally,
\[
\begin{aligned}
\frac1T\sum_{t=0}^{T-1}\sum_{k=0}^{t-1}\beta^{t-1-k}\sigma_k
&=\frac1T\sum_{k=0}^{T-2}\sigma_k\sum_{j=0}^{T-2-k}\beta^j
\le\frac{\bar\sigma_T}{1-\beta}.
\end{aligned}
\]
Averaging \eqref{eq:delta-solved} and bounding the initial geometric
sum gives \eqref{eq:delta-average}.
\end{proof}

\begin{lemma}
\label{lem:mismatch-variation}
The mismatch satisfies
\begin{equation}
\left(\E\|\delta^{(t)}\|_2^2\right)^{1/2}
\le\beta\Delta_t+\sqrt N\sigma_t.
\label{eq:mismatch-bound}
\end{equation}
The average multiplier variation satisfies
\begin{equation}
\begin{aligned}
\frac{\mathcal V_T}{T}
\le{}&\frac{(1+\beta)\Delta_0}{\sqrt N\,T(1-\beta)}
 +\frac{2\eta_\lambda B\sqrt{u_K}}{1-\beta}
+\frac{1+\beta^2}{1-\beta}\bar\sigma_T.
\end{aligned}
\label{eq:variation-bound}
\end{equation}
\end{lemma}

\begin{proof}
Nonnegative double stochasticity implies $\|W\|_2=1$.
Using
$\delta^{(t)}=(W-J)\lambda^{(t)}+We^{(t)}$
and then taking the $L_2$ norm proves \eqref{eq:mismatch-bound}.

For the variation, projection nonexpansiveness and
$\lambda^{(t)}\in[0,\Lambda]^N$ give
\[
\begin{aligned}
&\|\lambda^{(t+1)}-\lambda^{(t)}\|_2\\
&\quad\le\|(W-I)\lambda^{(t)}+We^{(t)}
                     +\eta_\lambda\widehat g^{(t)}\|_2\\
&\quad\le(1+\beta)\|(I-J)\lambda^{(t)}\|_2
 +\sqrt N\sigma_t+\eta_\lambda\|\widehat g^{(t)}\|_2.
\end{aligned}
\]
Here we used $(W-I)\lambda=(W-J)(I-J)\lambda-(I-J)\lambda$.
Since
$|\bar\lambda_{t+1}-\bar\lambda_t|
 \le N^{-1/2}\|\lambda^{(t+1)}-\lambda^{(t)}\|_2$,
\[
\E|\bar\lambda_{t+1}-\bar\lambda_t|
\le\frac{1+\beta}{\sqrt N}\Delta_t
       +\sigma_t+\eta_\lambda B\sqrt{u_K}.
\]
Average and apply \eqref{eq:delta-average}. The two resulting
coefficients simplify as
\[
1+\frac{1+\beta}{1-\beta}=\frac2{1-\beta},\qquad
1+\frac{\beta(1+\beta)}{1-\beta}=\frac{1+\beta^2}{1-\beta},
\]
which gives \eqref{eq:variation-bound}.
\end{proof}

The mean of the mixed multipliers is generally not $\bar\lambda_t$.
For the comparison analysis, we use
\[
\begin{aligned}
m_t&:=\frac1N\1^\top\lambda^{b(t)}
     =\frac1N\1^\top\widetilde\lambda^{(t)},\\
\widetilde\Delta_t
&:=\left(\E\|(I-J)\widetilde\lambda^{(t)}\|_2^2\right)^{1/2},\\
\overline{\widetilde\Delta}_T
&:=\frac1T\sum_{t=0}^{T-1}\widetilde\Delta_t.
\end{aligned}
\]

\begin{lemma}
\label{lem:mixed-disagreement}
The mixed-multiplier disagreement obeys
\begin{equation}
\begin{aligned}
\overline{\widetilde\Delta}_T
\le{}&\frac{\beta\Delta_0}{T(1-\beta)}
 +\frac{\beta\eta_\lambda\sqrt N B\sqrt{u_K}}{1-\beta}
+\frac{\beta\sqrt N}{1-\beta}\bar\sigma_T.
\end{aligned}
\label{eq:mixed-disagreement-bound}
\end{equation}
\end{lemma}

\begin{proof}
The identity
\[
(I-J)\widetilde\lambda^{(t)}
=(W-J)(I-J)\lambda^{(t)}+(W-J)e^{(t)}
\]
implies
$\widetilde\Delta_t\le\beta\Delta_t+\beta\sqrt N\sigma_t$.
Average this inequality and use \eqref{eq:delta-average}; the trigger
coefficient is $\beta^2/(1-\beta)+\beta=\beta/(1-\beta)$.
\end{proof}

\section{Lagrangian Gap}

Let
\[
\begin{aligned}
C_r:=B(1+\frac1N\sum_i m_i),\qquad
\kappa_M:=\left(\sum_i\left(\frac{m_i}{N}\right)^2\right)^{1/2}.
\end{aligned}
\]

\begin{lemma}
\label{lem:explicit-transfer}
Under Assumption \ref{ass:app-main-self-local}, for every iteration $t$, we have
\begin{equation}
\mathfrak T_c(\pi;\pi^{(t)})=0,
\qquad
|\mathfrak T_r(\pi;\pi^{(t)})|\le C_r.
\label{eq:transfer-bounds}
\end{equation}
Hence, for every $\lambda\ge0$,
$|\mathfrak T_r-\lambda\mathfrak T_c|\le C_r$.
\end{lemma}

\begin{proof}

Under Assumption \ref{ass:app-main-self-local}, the stage cost of agent $k$
depends only on $(s_k,a_k)$. Since both the transition kernel and
$\pi^{(t)}$ factorize, the law of the subsequent local trajectory
depends on $(s,a)$ only through $(s_k,a_k)$. Hence we may write
\[
A_{c,k}^{\pi^{(t)}}(s,a)=h_{c,k}^{(t)}(s_k,a_k).
\]
By the definition of the advantage,
\[
\sum_{b\in\cA_k}\pi_k^{(t)}(b\mid s_k)h_{c,k}^{(t)}(s_k,b)=0.
\]
For $k\ne i$, the product policy gives
$\Pr(a_k=b\mid s,a_i)=\pi_k^{(t)}(b\mid s_k)$. Conditioning first
on $(s,a_i)$ therefore yields
\begin{align*}
\E\!\left[h_{c,k}^{(t)}(s_k,a_k)\mid s_i,a_i\right]
&=\E\!\left[
  \sum_{b\in\cA_k}\pi_k^{(t)}(b\mid s_k)h_{c,k}^{(t)}(s_k,b)
  \,\middle|\,s_i,a_i\right]\\
&=0.
\end{align*}
For $k=i$, the term $h_{c,i}^{(t)}(s_i,a_i)$ is determined by
$(s_i,a_i)$. Since $i\in\cM(i)$, it follows that
\begin{align*}
\cA_{c,i}^{\pi^{(t)}}(s_i,a_i)
&=\frac1N\sum_{k\in\cM(i)}
  \E\!\left[h_{c,k}^{(t)}(s_k,a_k)\mid s_i,a_i\right]\\
&=\frac1N h_{c,i}^{(t)}(s_i,a_i).
\end{align*}
Summing over $i$ and applying Lemma~\ref{lem:value-decomposition} gives
\[
\sum_i\cA_{c,i}^{\pi^{(t)}}(s_i,a_i)
=\frac1N\sum_i A_{c,i}^{\pi^{(t)}}(s,a)
=A_c^{\pi^{(t)}}(s,a).
\]
Under the comparator law $(d_\rho^\pi,\pi)$, the marginal law of
$(s_i,a_i)$ is $(d_{\rho,i}^\pi,\pi_i)$. Thus
we have
\[
\mathfrak T_c(\pi;\pi^{(t)})
=\E_{d_\rho^\pi,\pi}\!\left[
 A_c^{\pi^{(t)}}(s,a)-\sum_i\cA_{c,i}^{\pi^{(t)}}(s_i,a_i)
 \right]=0.
\]

$0\le r_k\le1$ implies that $Q$ and $V$ lie in $[0,B]$. Hence
$\|A_{r,k}^{\pi^{(t)}}\|_\infty\le B$ and
$\|A_r^{\pi^{(t)}}\|_\infty\le B$. By the definition of the local
conditional advantage,
\[
\|\cA_{r,i}^{\pi^{(t)}}\|_\infty
\le\frac1N\sum_{k\in\cM(i)}\|A_{r,k}^{\pi^{(t)}}\|_\infty
\le\frac{Bm_i}{N}.
\]
Applying the triangle inequality,
we obtain
\begin{align*}
|\mathfrak T_r(\pi;\pi^{(t)})|
&\le \|A_r^{\pi^{(t)}}\|_\infty
   +\sum_i\|\cA_{r,i}^{\pi^{(t)}}\|_\infty\\
&\le B+\frac{B}{N}\sum_i m_i
 =B(1+\bar m)=C_r.
\end{align*}
Since $\mathfrak T_c(\pi;\pi^{(t)})=0$, the same bound holds for
$|\mathfrak T_r-\lambda\mathfrak T_c|$ for every $\lambda\ge0$.
\end{proof}

\begin{lemma}
\label{lem:primal-regret-explicit}
For every fixed initial distribution $\mu$,
\begin{equation}
\begin{aligned}
&\frac1T\sum_{t=0}^{T-1}
 \E[\mathcal L(\mu,m_t)-\mathcal L(\pi^{(t)},m_t)]\\
&\quad\le\frac{D_\Pi}{\eta_\pi T}
 +2\eta_\pi(1+\Lambda)^2B^4u_K\kappa_A
 +BC_r+B^2\kappa_M\overline{\widetilde\Delta}_T.
\end{aligned}
\label{eq:primal-regret-explicit}
\end{equation}
where $D_\Pi:=\sum_i\log|\cA_i|$.
\end{lemma}

\begin{proof}
Apply
\eqref{eq:statewise-eg} at each local state with
$q=\pi_i^{(t)}$, $q^+=\pi_i^{(t+1)}$, $p=\pi_i$,
$\eta=\eta_\pi B$, and $z=\widehat A_{L,i}^{(t)}$.
The sampled baseline gives
$\sum_{a_i}\pi_i^{(t)}(a_i\mid s_i)\widehat A_{L,i}^{(t)}(s_i,a_i)=0$
for every realized table. Define
\[
\mathcal K_t(\pi)
:=\sum_i\E_{s_i\sim d_{\rho,i}^\pi}
       \KL\bigl(\pi_i(\cdot\mid s_i)\|\pi_i^{(t)}(\cdot\mid s_i)\bigr).
\]
After weighting by $d_{\rho,i}^\pi$, summing over agents and states, and
taking conditional expectation, \eqref{eq:app-A-unbiased} gives
\[
\begin{aligned}
&\sum_i\E_{d_{\rho,i}^\pi,\pi_i}
 \bigl[\cA_{r,i}^{\pi^{(t)}}
       -\widetilde\lambda_i^{(t)}\cA_{c,i}^{\pi^{(t)}}\bigr]\\
&\quad\le
 \frac{\mathcal K_t(\pi)-\E[\mathcal K_{t+1}(\pi)\mid\cF_t]}
      {\eta_\pi B}\\
&\qquad\quad+\frac{\eta_\pi B}{2}
 \E\left[\sum_i\E_{s_i\sim d_{\rho,i}^\pi}
 \|\widehat A_{L,i}^{(t)}(s_i,\cdot)\|_\infty^2
 \,\middle|\,\cF_t\right].
\end{aligned}
\]
Take total expectation and sum over $t$.
$\mathcal K_T\ge0$ by telescoping KL terms, and uniform
initialization gives $\mathcal K_0\le D_\Pi$.
Using \eqref{eq:uniform-state-sampling}, we obtain
\begin{equation}
\begin{aligned}
&\frac BT\sum_{t=0}^{T-1}\E\left[
 \sum_i\E_{d_{\rho,i}^\pi,\pi_i}
 \bigl[\cA_{r,i}^{\pi^{(t)}}
       -\widetilde\lambda_i^{(t)}\cA_{c,i}^{\pi^{(t)}}\bigr]\right]\\
&\quad\le\frac{D_\Pi}{\eta_\pi T}
             +2\eta_\pi(1+\Lambda)^2B^4u_K\kappa_A.
\end{aligned}
\label{eq:local-primal-regret}
\end{equation}

By Performance Difference Lemma, we obtain
\begin{align*}
J_\diamond(\pi)-J_\diamond(\pi^{(t)})
&=\sum_{h\ge0}\gamma^h\E_{\rho,\pi}[A(s^h,a^h)]
=B\ \E_{d_\rho^\pi,\pi}[A_\diamond^{\pi^{(t)}}].
\end{align*}

For brevity, write
\(
u_{\diamond,i}:=
\E_{d_{\rho,i}^\pi,\pi_i}[\cA_{\diamond,i}^{\pi^{(t)}}].
\)
Subtracting $m_t$ times the cost identity from the reward identity
gives
\begin{align*}
&\mathcal L(\pi,m_t)-\mathcal L(\pi^{(t)},m_t)\\
&\quad=B\sum_i(u_{r,i}-m_tu_{c,i})
  +B\bigl(\mathfrak T_r(\pi;\pi^{(t)})
          -m_t\mathfrak T_c(\pi;\pi^{(t)})\bigr)\\
&\quad\le B\sum_i(u_{r,i}-m_tu_{c,i})+BC_r,
\end{align*}
where the inequality follows from \eqref{eq:transfer-bounds}.

To apply \eqref{eq:local-primal-regret}, write
\begin{align*}
\sum_i(u_{r,i}-m_tu_{c,i})
={}&\sum_i(u_{r,i}-\widetilde\lambda_i^{(t)}u_{c,i})+\sum_i(\widetilde\lambda_i^{(t)}-m_t)u_{c,i}.
\end{align*}
Since $J\widetilde\lambda^{(t)}=m_t\1$ and $\|\cA_{c,i}^\pi\|_\infty\le \frac{Bm_i}{N}$,
Cauchy--Schwarz gives
\begin{align*}
\left|\sum_i(\widetilde\lambda_i^{(t)}-m_t)u_{c,i}\right|
&\le \|(I-J)\widetilde\lambda^{(t)}\|_2
      \left(\sum_i u_{c,i}^2\right)^{1/2}\\
&\le B\kappa_M\|(I-J)\widetilde\lambda^{(t)}\|_2.
\end{align*}
Multiplying this bound by $B$, taking total expectation, and
averaging over $t$, we obtain from \eqref{eq:local-primal-regret}
and $\E\|(I-J)\widetilde\lambda^{(t)}\|_2\le\widetilde\Delta_t$
that
\begin{align*}
&\frac1T\sum_{t=0}^{T-1}
 \E[\mathcal L(\pi,m_t)-\mathcal L(\pi^{(t)},m_t)]\\
&\quad\le \frac{D_\Pi}{\eta_\pi T}
 +2\eta_\pi(1+\Lambda)^2B^4u_K\kappa_A
 +BC_r+B^2\kappa_M\overline{\widetilde\Delta}_T.
\end{align*}
\end{proof}

\begin{lemma}
\label{lem:dual-regret-active}
For every fixed $\lambda\in[0,\Lambda]$,
\begin{equation}
\begin{aligned}
&\frac1T\sum_{t=0}^{T-1}
 \E[\mathcal L(\pi^{(t)},m_t)-\mathcal L(\pi^{(t)},\lambda)]\\
&\quad\le\frac{\Lambda^2}{2\eta_\lambda T}
 +\frac{\eta_\lambda B^2u_K}{2}
 +\frac{B\sqrt{u_K}}{\sqrt N}\overline{\widetilde\Delta}_T\\
&\qquad\quad
 +\frac{\Lambda}{\eta_\lambda T}\sum_{t=0}^{T-1}\sigma_t
 +\frac1{2\eta_\lambda T}\sum_{t=0}^{T-1}\sigma_t^2.
\end{aligned}
\label{eq:dual-regret-active}
\end{equation}
\end{lemma}

\begin{proof}
Fix $\lambda\in[0,\Lambda]$ and write
$D_t:=\|\lambda^{(t)}-\lambda\1\|_2^2$.
Since $\Proj_{[0,\Lambda]}(\lambda)=\lambda$, applying
nonexpansiveness to each coordinate
and summing over $i$ gives
\begin{align*}
D_{t+1}
&\le \|\widetilde\lambda^{(t)}-\lambda\1
           +\eta_\lambda\widehat g^{(t)}\|_2^2\\
&=\|\widetilde\lambda^{(t)}-\lambda\1\|_2^2
  +\eta_\lambda^2\|\widehat g^{(t)}\|_2^2\\
&\quad+2\eta_\lambda
  \ip{\widetilde\lambda^{(t)}-\lambda\1}{\widehat g^{(t)}}.
\end{align*}
Let $\bar{\widehat g}^{(t)}:=N^{-1}\1^\top\widehat g^{(t)}$.
Using $J\widetilde\lambda^{(t)}=m_t\1$ and
$J\widehat g^{(t)}=\bar{\widehat g}^{(t)}\1$, the orthogonality
of the ranges of $J$ and $I-J$ gives
\begin{align*}
\ip{\widetilde\lambda^{(t)}-\lambda\1}{\widehat g^{(t)}}
={}&N(m_t-\lambda)\bar{\widehat g}^{(t)}\\
 &+\ip{(I-J)\widetilde\lambda^{(t)}}{(I-J)\widehat g^{(t)}}.
\end{align*}
Substituting this decomposition and moving the mean term to the
left gives
\begin{align*}
(\lambda-m_t)\bar{\widehat g}^{(t)}
&\le
\frac{\|\widetilde\lambda^{(t)}-\lambda\1\|_2^2-D_{t+1}}
     {2\eta_\lambda N}
+\frac{\eta_\lambda}{2N}\|\widehat g^{(t)}\|_2^2\\
&\quad+\frac1N
  \ip{(I-J)\widetilde\lambda^{(t)}}{(I-J)\widehat g^{(t)}}.
\end{align*}
Since $m_t$ is $\cF_t$-measurable, the unbiased estimate
identifies the conditional expectation of the left-hand side:
\begin{align*}
\E[(\lambda-m_t)\bar{\widehat g}^{(t)}\mid\cF_t]
&=(\lambda-m_t)(J_c(\pi^{(t)})-d)\\
&=\mathcal L(\pi^{(t)},m_t)-\mathcal L(\pi^{(t)},\lambda).
\end{align*}

To bound the distance term, recall that
$e^{(t)}=\lambda^{b(t)}-\lambda^{(t)}$ and
$\widetilde\lambda^{(t)}=W\lambda^{b(t)}$. Since $W\1=\1$,
$\|W\|_2=1$, and $\|e^{(t)}\|_2\le\sqrt N\sigma_t$,
\begin{align*}
\|\widetilde\lambda^{(t)}-\lambda\1\|_2
&=\|W(\lambda^{(t)}-\lambda\1+e^{(t)})\|_2
\le \sqrt{D_t}+\sqrt N\sigma_t.
\end{align*}
Both $\lambda_i^{(t)}$ and $\lambda$ lie in $[0,\Lambda]$, so
$\sqrt{D_t}\le\sqrt N\Lambda$. Squaring the preceding bound yields
\[
\|\widetilde\lambda^{(t)}-\lambda\1\|_2^2
\le D_t+2N\Lambda\sigma_t+N\sigma_t^2.
\]

For the remaining terms, \eqref{eq:sampling-second-moments} gives
$\E\|\widehat g^{(t)}\|_2^2\le NB^2u_K$. Since $I-J$ is an
orthogonal projection, Cauchy--Schwarz gives
\begin{align*}
&\E\!\left[
  \ip{(I-J)\widetilde\lambda^{(t)}}{(I-J)\widehat g^{(t)}}
  \right]\\
&\quad\le
  \bigl(\E\|(I-J)\widetilde\lambda^{(t)}\|_2^2\bigr)^{1/2}
  \bigl(\E\|(I-J)\widehat g^{(t)}\|_2^2\bigr)^{1/2}\\
&\quad\le \widetilde\Delta_t\,\sqrt N B\sqrt{u_K}.
\end{align*}
Taking total expectation in the one-step inequality and substituting
these bounds, we obtain
\begin{align*}
&\E[\mathcal L(\pi^{(t)},m_t)-\mathcal L(\pi^{(t)},\lambda)]\\
&\quad\le
 \frac{\E D_t-\E D_{t+1}}{2\eta_\lambda N}
 +\frac{\eta_\lambda B^2u_K}{2}
 +\frac{B\sqrt{u_K}}{\sqrt N}\widetilde\Delta_t\\
&\qquad
 +\frac{\Lambda\sigma_t}{\eta_\lambda}
 +\frac{\sigma_t^2}{2\eta_\lambda}.
\end{align*}
Finally, the distance terms telescope:
\[
\frac1T\sum_{t=0}^{T-1}
\frac{\E D_t-\E D_{t+1}}{2\eta_\lambda N}
=\frac{\E D_0-\E D_T}{2\eta_\lambda NT}
\le\frac{\Lambda^2}{2\eta_\lambda T},
\]
where $D_0\le N\Lambda^2$ and $D_T\ge0$. Averaging the remaining
terms and using
$T^{-1}\sum_{t=0}^{T-1}\widetilde\Delta_t
=\overline{\widetilde\Delta}_T$
proves \eqref{eq:dual-regret-active}.
\end{proof}

\section{Theoretical
Guarantee}
\label{app:fixed-batch}

We now present the analysis of Algorithm 1.

\begin{lemma}
\label{lem:app-fb-slater}
Use $m_t$, $\widetilde\Delta_t$, and
$\overline{\widetilde\Delta}_T$ from Appendix~\ref{app:network}, and define
$
 \mathcal M_T:=\frac1T\sum_{t=0}^{T-1}\E m_t.
$ Then
\begin{equation}
 \xi\mathcal M_T\le B+\Gamma_T.
 \label{eq:app-fb-first-moment}
\end{equation}
Moreover,
\begin{equation}
 \mathsf C_T\le
 \frac{B+\Gamma_T}{\Lambda}
       +\frac{\Lambda}{2\eta_\lambda T}.
 \label{eq:app-fb-direct-feasibility}
\end{equation}
where
\begin{equation}
\begin{aligned}
 \Gamma_T:={}&BC_r+\frac{D_\Pi}{\eta_\pi T}
+2\eta_\pi(1+\Lambda)^2B^4u_K\kappa_A\\
 &+\left(B^2\kappa_M+\frac{B\sqrt{u_K}}{\sqrt N}\right)
                    \overline{\widetilde\Delta}_T\\
 &+\frac{\eta_\lambda B^2u_K}{2}
       +\frac{\Lambda}{\eta_\lambda T}\sum_{t=0}^{T-1}\sigma_t
 +\frac1{2\eta_\lambda T}\sum_{t=0}^{T-1}\sigma_t^2.
\end{aligned}
\label{eq:fb-comparison-remainder}
\end{equation}
\end{lemma}

\begin{proof}

Fix $\ell\in[0,\Lambda]$. In the dual comparison
\eqref{eq:dual-regret-active}, retain the initial distance to
$\ell\1$ and use $\lambda^{(0)}=0$:
\[
\frac{\|\lambda^{(0)}-\ell\1\|_2^2
      -\E\|\lambda^{(T)}-\ell\1\|_2^2}{2\eta_\lambda NT}
\le \frac{N\ell^2}{2\eta_\lambda NT}
= \frac{\ell^2}{2\eta_\lambda T}.
\]

Apply the primal comparison \eqref{eq:primal-regret-explicit}
to the Slater policy $\pi_f$. Add the dual comparison and cancel
$\mathcal L(\pi^{(t)},m_t)$ to obtain
\begin{equation}
\begin{aligned}
&\frac1T\sum_{t=0}^{T-1}\E\bigl[
  \mathcal L(\pi_f,m_t)-\mathcal L(\pi^{(t)},\ell)\bigr]
\le \Gamma_T+\frac{\ell^2}{2\eta_\lambda T}.
\end{aligned}
\label{eq:fb-comparison}
\end{equation}

Expand $\mathcal L$ and use $J_c(\pi_f)\le d-\xi$,
$\mathcal M_T\ge0$, and $0\le J_r\le B$:
\[
\begin{aligned}
&\frac1T\sum_{t=0}^{T-1}\E\bigl[
  \mathcal L(\pi_f,m_t)-\mathcal L(\pi^{(t)},\ell)\bigr]\\
&\quad=J_r(\pi_f)-J_r(\mu_T)
      +(d-J_c(\pi_f))\mathcal M_T
      +\ell\bigl(J_c(\mu_T)-d\bigr)\\
&\quad\ge -B+\xi\mathcal M_T+\ell\bigl(J_c(\mu_T)-d\bigr).
\end{aligned}
\]
Combining this bound with \eqref{eq:fb-comparison} gives
\[
\xi\mathcal M_T+\ell\bigl(J_c(\mu_T)-d\bigr)
\le B+\Gamma_T+\frac{\ell^2}{2\eta_\lambda T}.
\]

Set $\ell=0$ to obtain
\[
\xi\mathcal M_T\le B+\Gamma_T.
\]
Set $\ell=\Lambda$ and use $\xi\mathcal M_T\ge0$ to obtain
\[
\Lambda\bigl(J_c(\mu_T)-d\bigr)
\le B+\Gamma_T+\frac{\Lambda^2}{2\eta_\lambda T}.
\]
Divide by $\Lambda$ and take the positive part:
\[
\mathsf C_T=[J_c(\mu_T)-d]_+
\le \frac{B+\Gamma_T}{\Lambda}
   +\frac{\Lambda}{2\eta_\lambda T}.
\]
\end{proof}

Define
\begin{equation}
\mathfrak S(\theta,\lambda)
:=\sum_i\E_{d_{\rho,i}^{\pi_\theta},\pi_{\theta_i}}
       \left[(\cA_{L,i}^{\pi_\theta,\lambda})^2\right].
\label{eq:stationarity-measure}
\end{equation}

\begin{lemma}
\label{lem:app-fisher-stationarity}
For every finite-softmax policy,
\begin{equation}
\nabla_\theta\mathcal L(\theta,\lambda)^\top F(\theta)^\dagger
\nabla_\theta\mathcal L(\theta,\lambda)
=B^2\mathfrak S(\theta,\lambda).
\label{eq:app-fisher-stationarity}
\end{equation}
In particular, $\mathfrak S(\theta,\lambda)=0$ if and only if
$\nabla_\theta\mathcal L(\theta,\lambda)=0$.
\end{lemma}

\begin{proof}
For a fixed local state, use $p,a,d_i$ from the proof of
Lemma~\ref{lem:natural-gradient}. The centering identity gives
$p^\top a=0$, so
\[
g_i(s_i)=Bd_i\diag(p)a.
\]
A logit-gradient block sums to zero. Hence every natural-gradient
representative in \eqref{eq:natural-gradient-family} satisfies
\[
\begin{aligned}
\nabla_{\theta_i}\mathcal L^\top w_i
&=B\sum_{s_i}g_i(s_i)^\top a(s_i)\\
&=B^2\sum_{s_i}d_i\sum_{a_i}p(a_i)a(s_i,a_i)^2.
\end{aligned}
\]
Taking $w_i=F_i^\dagger\nabla_{\theta_i}\mathcal L$ and summing over
$i$ proves \eqref{eq:app-fisher-stationarity}. If $\mathfrak S=0$, every
local advantage vanishes because the occupancy and action weights are
positive, and therefore every gradient block vanishes. The reverse
implication follows directly from \eqref{eq:app-fisher-stationarity}.
\end{proof}

Let $Q_{\rm tab}:=\sum_i|\cS_i||\cA_i|$ and
$\tau_0:=(1-\gamma)/2$. For the geometric horizon in
Appendix~\ref{app:sampling},
\begin{equation}
\begin{aligned}
 C_{\rm geom}&:=\E[e^{\tau_0H}H^2]
 =\frac{(1-\gamma)e^{\tau_0}(1+\gamma e^{\tau_0})}
           {(1-\gamma e^{\tau_0})^3}<\infty.
\end{aligned}
\label{eq:fb-geometric-exponential-moment}
\end{equation}

\begin{lemma}
\label{lem:fb-step}
Suppose
\begin{equation}
 a_sB\eta_\pi(1+\Lambda)\le\tau_0.
 \label{eq:app-fb-one-step-condition}
\end{equation}
For
$\mathcal I_t:=\mathcal L(\theta^{(t+1)},\bar\lambda_t)
-\mathcal L(\theta^{(t)},\bar\lambda_t)$,
\begin{equation}
\begin{aligned}
 \E[\mathcal I_t\mid\cF_t]
 \ge{}&\frac{\eta_\pi B^2}{4}\mathfrak S_t
       -\frac{\eta_\pi B^4}{2}\|\delta^{(t)}\|_2^2\\
 &-C_0\eta_\pi^2L_t^2
       -\frac{C_0^2}{B^2}\eta_\pi^3L_t^4.
\end{aligned}
\label{eq:fb-step}
\end{equation}
where $L_t:=1+\max_i\widetilde\lambda_i^{(t)}$ and
$C_0:=2C_HB^2Q_{\rm tab}C_{\rm geom}$.
\end{lemma}

\begin{proof}
Hold $\bar\lambda_t$ fixed and write
$\mathcal L_t(\theta)=\mathcal L(\theta,\bar\lambda_t)$.
Set $w=\theta^{(t+1)}-\theta^{(t)}=\eta_\pi B\widehat A_L^{(t)}$.
Apply Taylor's formula along $\theta^{(t)}+sw$:
\[
\begin{aligned}
 \mathcal I_t
 &=\nabla_\theta\mathcal L_t(\theta^{(t)})^\top w+R_t,\\
 R_t
 &=\int_0^1(1-s)\,
   w^\top\nabla_\theta^2\mathcal L_t(\theta^{(t)}+sw)w\,ds.
\end{aligned}
\]

For the linear term, set $A_i=\cA_{L,i}^{\pi^{(t)},\bar\lambda_t}$
and $C_i=\cA_{c,i}^{\pi^{(t)}}$. Write $\E_{i,t}$ for expectation
under $d_{\rho,i}^{\pi^{(t)}}\pi_i^{(t)}$. Substituting
$\delta_i^{(t)}=\widetilde\lambda_i^{(t)}-\bar\lambda_t$ into
\eqref{eq:app-A-unbiased} gives
\[
 \E[\widehat A_{L,i}^{(t)}\mid\cF_t]
 =A_i-\delta_i^{(t)}C_i.
\]
Apply the policy-gradient identity, then use
$2x(x-y)\ge x^2-y^2$ and $|C_i|\le B$:
\[
\begin{aligned}
 &\E[\nabla_\theta\mathcal L_t(\theta^{(t)})^\top w\mid\cF_t]\\
 &\quad=\eta_\pi B^2\sum_i
   \E_{i,t}\bigl[A_i(A_i-\delta_i^{(t)}C_i)\bigr]\\
 &\quad\ge\frac{\eta_\pi B^2}{2}\sum_i
   \Bigl(\E_{i,t}[A_i^2]-(\delta_i^{(t)})^2\E_{i,t}[C_i^2]\Bigr)\\
 &\quad\ge\frac{\eta_\pi B^2}{2}\mathfrak S_t
   -\frac{\eta_\pi B^4}{2}\|\delta^{(t)}\|_2^2.
\end{aligned}
\]

For the remainder, apply Lemma~\ref{lem:fb-curvature} at
$\theta^{(t)}+sw$ with reference $\theta^{(t)}$:
\[
\begin{aligned}
 |R_t|
 &\le C_H(1+\sqrt{\mathfrak S_t})\|w\|_\infty^2
      \int_0^1(1-s)e^{a_s s\|w\|_\infty/2}\,ds\\
 &\le \frac{C_H}{2}(1+\sqrt{\mathfrak S_t})
      e^{a_s\|w\|_\infty/2}\|w\|_\infty^2.
\end{aligned}
\]

Let $H_{jk}$ be the horizon of rollout $k$ for table entry $j$.
Set $Z_j=K^{-1}\sum_{k=1}^K H_{jk}$, $Z=\max_j Z_j$, and
$f(z)=e^{\tau_0z}z^2$. Use monotonicity of $f$ for the maximum
and Jensen's inequality for each batch:
\begin{equation}
\begin{aligned}
 \E[f(Z)\mid\cF_t]
 &\le\sum_{j=1}^{Q_{\rm tab}}\E[f(Z_j)\mid\cF_t]\\
 &\le\frac1K\sum_{j=1}^{Q_{\rm tab}}\sum_{k=1}^K
       \E[f(H_{jk})\mid\cF_t]\\
 &=Q_{\rm tab}C_{\rm geom}.
\end{aligned}
\label{eq:fb-max-horizon-moment}
\end{equation}
Use the sampled-baseline bound
$\|\widehat A_L^{(t)}\|_\infty\le2L_tZ$, $L_t\le1+\Lambda$,
and \eqref{eq:app-fb-one-step-condition} to obtain
\[
 \|w\|_\infty\le2\eta_\pi BL_tZ,\qquad
 \frac{a_s}{2}\|w\|_\infty
 \le a_s\eta_\pi BL_tZ\le\tau_0Z.
\]
Substitute into the remainder bound and take conditional expectations:
\[
\begin{aligned}
 \E[|R_t|\mid\cF_t]
 &\le 2C_HB^2\eta_\pi^2L_t^2(1+\sqrt{\mathfrak S_t})
      \E[e^{\tau_0Z}Z^2\mid\cF_t]\\
 &\le C_0\eta_\pi^2L_t^2(1+\sqrt{\mathfrak S_t}).
\end{aligned}
\]

Subtract the remainder bound from the linear lower bound. Apply
Young's inequality to the mixed term:
\[
 C_0\eta_\pi^2L_t^2\sqrt{\mathfrak S_t}
 \le \frac{\eta_\pi B^2}{4}\mathfrak S_t
    +\frac{C_0^2}{B^2}\eta_\pi^3L_t^4.
\]
Collecting terms gives \eqref{eq:fb-step}.
\end{proof}

\begin{lemma}
\label{lem:app-fb-generic}
Suppose
\begin{equation}
 (4\max_i |\mathcal S_i|-2)B\eta_\pi(1+\Lambda)\le\tau_0.
 \label{eq:app-fb-generic-small-step}
\end{equation}
Then
\begin{equation}
\begin{aligned}
 \mathsf S_T\le{}&\frac{4(1+2\Lambda)}{\eta_\pi BT}
       +2B^2\mathcal D_T^2+\frac{4\mathcal V_T}{\eta_\pi BT}\\
 &+\frac{4C_0\eta_\pi}{B^2T}\sum_{t=0}^{T-1}\E L_t^2\\
 &+\frac{4C_0^2\eta_\pi^2}{B^4T}\sum_{t=0}^{T-1}\E L_t^4.
\end{aligned}
\label{eq:app-fb-generic}
\end{equation}
For $j=2,4$, the multiplier moments satisfy
\begin{equation}
 \frac1T\sum_{t=0}^{T-1}\E L_t^j
 \le(1+\Lambda)^{j-1}(1+N\mathcal M_T).
 \label{eq:app-fb-multiplier-moments}
\end{equation}
\end{lemma}

\begin{proof}
Set $\Phi_t=\mathcal L(\theta^{(t)},\bar\lambda_t)$.
Add and subtract $\Phi_{t+1}$ in $\mathcal I_t$:
\[
\begin{aligned}
 \mathcal I_t
 &=\Phi_{t+1}-\Phi_t
   +\mathcal L(\theta^{(t+1)},\bar\lambda_t)
   -\mathcal L(\theta^{(t+1)},\bar\lambda_{t+1})\\
 &=\Phi_{t+1}-\Phi_t
   +(\bar\lambda_{t+1}-\bar\lambda_t)
    \bigl(J_c(\pi^{(t+1)})-d\bigr).
\end{aligned}
\]
Sum over $t$ and use $|J_c(\pi^{(t+1)})-d|\le B$ and
$-\Lambda B\le\Phi_t\le(1+\Lambda)B$:
\[
\begin{aligned}
 \sum_{t=0}^{T-1}\E\mathcal I_t
 &\le \E[\Phi_T-\Phi_0]
    +B\sum_{t=0}^{T-1}\E|\bar\lambda_{t+1}-\bar\lambda_t|\\
 &\le (1+2\Lambda)B+B\mathcal V_T.
\end{aligned}
\]

Take expectations in \eqref{eq:fb-step}, sum over $t$, and rearrange:
\[
\begin{aligned}
 \frac{\eta_\pi B^2T}{4}\mathsf S_T
 &\le (1+2\Lambda)B+B\mathcal V_T
      +\frac{\eta_\pi B^4T}{2}\mathcal D_T^2\\
 &\quad+C_0\eta_\pi^2\sum_{t=0}^{T-1}\E L_t^2
      +\frac{C_0^2}{B^2}\eta_\pi^3\sum_{t=0}^{T-1}\E L_t^4.
\end{aligned}
\]
Divide by $\eta_\pi B^2T/4$ to obtain \eqref{eq:app-fb-generic}.

For $j=2,4$, use $0\le\widetilde\lambda_i^{(t)}\le\Lambda$ to bound
\[
\begin{aligned}
 L_t^j
 &\le (1+\Lambda)^{j-1}
      \Bigl(1+\max_i\widetilde\lambda_i^{(t)}\Bigr)\\
 &\le (1+\Lambda)^{j-1}
      \Bigl(1+\sum_i\widetilde\lambda_i^{(t)}\Bigr)\\
 &=(1+\Lambda)^{j-1}(1+Nm_t).
\end{aligned}
\]
Average over $t$ and use
$\mathcal M_T=T^{-1}\sum_{t=0}^{T-1}\E m_t$
to obtain \eqref{eq:app-fb-multiplier-moments}.
\end{proof}

For a polynomial trigger
$\sigma_t=\eta_\lambda c_0(t+1)^{-\alpha}$ with $\alpha\ge0$, define
\[
\begin{aligned}
 H_{T,a}&:=\sum_{t=0}^{T-1}(t+1)^{-a},\\
 C_\Delta&:=\frac{\sqrt N(B\sqrt{u_K}+\beta c_0)}{1-\beta}.
\end{aligned}
\]
Zero initialization and \eqref{eq:delta-solved} imply
$\Delta_t\le\eta_\lambda C_\Delta$. Equations
\eqref{eq:mismatch-bound} and \eqref{eq:variation-bound} consequently give
\begin{equation}
\begin{aligned}
 \mathcal D_T^2
 &\le\eta_\lambda^2(\beta C_\Delta+\sqrt N c_0)^2,\\
 \frac{\mathcal V_T}{T}
 &\le\eta_\lambda\left(
       \frac{1+\beta}{\sqrt N}C_\Delta+c_0+B\sqrt{u_K}\right).
\end{aligned}
\label{eq:fb-network-orders}
\end{equation}
These estimates are independent of $\Lambda$. Likewise,
\eqref{eq:mixed-disagreement-bound} gives
\[
 \overline{\widetilde\Delta}_T
 \le\frac{\beta\eta_\lambda\sqrt N B\sqrt{u_K}}{1-\beta}
       +\frac{\beta\sqrt N}{1-\beta}\bar\sigma_T.
\]
Substitution into \eqref{eq:app-fb-first-moment} yields
\begin{equation}
\begin{aligned}
 \mathcal M_T=O\biggl(&1+\frac1{\eta_\pi T}
              +\eta_\pi(1+\Lambda)^2+\eta_\lambda\\
       &+\frac{\Lambda H_{T,\alpha}}T
        +\frac{\eta_\lambda H_{T,2\alpha}}T\biggr).
\end{aligned}
\label{eq:fb-first-moment-order}
\end{equation}

\begin{theorem}
\label{thm:fb-final}
For the recursion \eqref{eq:appendix-recursions}, retain the conditional
sampling model, initialization, network assumptions, self-local costs,
and strict product Slater condition above. Fix $K\ge1$. For a prescribed
horizon $T$, choose
\begin{equation}
\begin{aligned}
 \Lambda&=\Lambda_0T^{1/5},&
 \eta_\pi&=c_\pi T^{-2/5},\\
 \eta_\lambda&=c_\lambda T^{-3/5},&
 \sigma_t&=\eta_\lambda c_0(t+1)^{-\alpha},
\end{aligned}
\label{eq:fb-schedules}
\end{equation}
where $\alpha\ge1/5$, $c_\lambda>0$, $c_0\ge0$,
$\Lambda_0\ge\max\{1,2B/\xi\}$, and the fixed $c_\pi>0$ obeys
\begin{equation}
 a_sBc_\pi(1+\Lambda_0)\le\tau_0.
 \label{eq:fb-coefficient-condition}
\end{equation}
Then
\begin{equation}
 \mathsf S_T=O(T^{-1/5}),\qquad
 \mathsf C_T=O(T^{-1/5}).
 \label{eq:fb-rates}
\end{equation}
For fixed tables and discount, the total conditional-rollout count is
\begin{equation}
 M=TK(Q_{\rm tab}+N)=\Theta(T).
 \label{eq:fb-sample-count}
\end{equation}
Hence both quantities in \eqref{eq:fb-rates} are $O(M^{-1/5})$.
Equivalently, both are at most $\epsilon$ after $O(\epsilon^{-5})$
conditional rollouts, with problem-dependent constants.
\end{theorem}

\begin{proof}
Substitute \eqref{eq:fb-schedules} into the left-hand side of
\eqref{eq:app-fb-generic-small-step}. For $T\ge1$,
\[
\begin{aligned}
 a_sB\eta_\pi(1+\Lambda)
 &=a_sBc_\pi\bigl(T^{-2/5}+\Lambda_0T^{-1/5}\bigr)\\
 &\le a_sBc_\pi(1+\Lambda_0)\le\tau_0.
\end{aligned}
\]

Set $H_{T,a}=\sum_{j=1}^Tj^{-a}$. For $\alpha\ge1/5$, use
\[
 H_{T,\alpha}
 \le 1+\int_1^T x^{-1/5}\,dx
 \le \tfrac54T^{4/5},
 \qquad H_{T,2\alpha}\le T.
\]
Substitute $\sigma_t=\eta_\lambda c_0(t+1)^{-\alpha}$ into
the two threshold terms of \eqref{eq:fb-comparison-remainder}:
\[
\begin{aligned}
 &\frac{\Lambda}{\eta_\lambda T}\sum_{t=0}^{T-1}\sigma_t
 +\frac{1}{2\eta_\lambda T}\sum_{t=0}^{T-1}\sigma_t^2\\
 &\quad=\frac{\Lambda c_0}{T}H_{T,\alpha}
       +\frac{\eta_\lambda c_0^2}{2T}H_{T,2\alpha}\\
 &\quad\le \tfrac54\Lambda_0c_0+\tfrac12\eta_\lambda c_0^2
 =O(1).
\end{aligned}
\]
Use $\overline{\widetilde\Delta}_T=O(\eta_\lambda)$ from
\eqref{eq:fb-network-orders} to bound the remaining terms:
\[
 \Gamma_T
 =O\!\left(1+\frac1{\eta_\pi T}
      +\eta_\pi(1+\Lambda)^2+\eta_\lambda\right)
 =O(1).
\]
Apply \eqref{eq:app-fb-first-moment} and
\eqref{eq:app-fb-direct-feasibility}:
\[
\begin{aligned}
 \mathcal M_T
 &\le \frac{B+\Gamma_T}{\xi}=O(1),\\
 \mathsf C_T
 &\le \frac{B+\Gamma_T}{\Lambda}
      +\frac{\Lambda}{2\eta_\lambda T}
 =O(T^{-1/5}).
\end{aligned}
\]

Use $\mathcal M_T=O(1)$ in \eqref{eq:app-fb-multiplier-moments}
and $\sigma_t\le c_0\eta_\lambda$ in \eqref{eq:fb-network-orders}:
\[
\begin{aligned}
 \frac1T\sum_{t=0}^{T-1}\E L_t^j
 &=O(\Lambda^{j-1}),\qquad j=2,4,\\
 \mathcal D_T^2&=O(\eta_\lambda^2),\qquad
 \frac{\mathcal V_T}{T}=O(\eta_\lambda).
\end{aligned}
\]
Substitute these bounds into \eqref{eq:app-fb-generic}, then apply
\eqref{eq:fb-schedules}:
\begin{equation}
\begin{aligned}
 \mathsf S_T
 &=O\!\left(
     \frac{\Lambda}{\eta_\pi T}
     +\eta_\pi\Lambda+\eta_\pi^2\Lambda^3
     +\eta_\lambda^2+\frac{\eta_\lambda}{\eta_\pi}
     \right)\\
 &=O\!\left(T^{-2/5}+T^{-1/5}+T^{-1/5}
            +T^{-6/5}+T^{-1/5}\right)\\
 &=O(T^{-1/5}).
\end{aligned}
\label{eq:fb-improved-stationarity}
\end{equation}

Count $K$ shared reward--cost rollouts per action-value entry
and $K$ rollouts per component-cost estimate:
\[
 M=T(KQ_{\rm tab}+KN)=TK(Q_{\rm tab}+N).
\]
For fixed $K$, $Q_{\rm tab}$, and $N$, substitute $T=\Theta(M)$
into \eqref{eq:fb-rates} to obtain
\[
 \max\{\mathsf S_T,\mathsf C_T\}=O(M^{-1/5}).
\]
Taking $T=\lceil(C/\epsilon)^5\rceil$ for a common rate constant
$C$ gives $\max\{\mathsf S_T,\mathsf C_T\}\le\epsilon$ with
$O(\epsilon^{-5})$ rollouts.
\end{proof}

\end{document}